\documentclass{article} 

\PassOptionsToPackage{table,dvipsnames}{xcolor}
\usepackage{paperstyle,times}

\usepackage[T1]{fontenc}
\usepackage[utf8]{inputenc}

\usepackage{amsmath,amssymb,amsfonts,amsthm,mathtools}
\usepackage{bm}
\usepackage{nicefrac}

\DeclareMathOperator*{\argmax}{arg\,max}
\DeclareMathOperator{\clip}{clip}
\DeclareMathOperator{\logit}{logit}
\newcommand{\ind}[1]{\mathbf{1}[#1]}

\usepackage{graphicx}
\usepackage{caption}
\usepackage{subcaption}
\usepackage{wrapfig}

\usepackage{booktabs}
\usepackage{multirow}
\usepackage{makecell}
\usepackage{adjustbox}
\usepackage{array}
\usepackage{float}
\usepackage{tabularx}

\usepackage[table,dvipsnames]{xcolor}
\usepackage{colortbl}

\usepackage[ruled,lined]{algorithm2e}

\usepackage{microtype}
\usepackage{enumitem}
\usepackage{chngcntr}
\usepackage{placeins}
\usepackage{xspace}

\definecolor{tempoNavy}{HTML}{13315C}  
\definecolor{tempoTeal}{HTML}{17A398}  
\definecolor{tempoSlate}{HTML}{5B6B85} 

\colorlet{inkblack}{tempoNavy!80}       
\colorlet{inkgraphite}{tempoNavy!65}    
\colorlet{inkslate}{tempoTeal!85!black} 

\colorlet{tabfocus}{tempoNavy!6}   
\colorlet{tabrow}{tempoNavy!10}    
\colorlet{tabhead}{tempoNavy!16}   
\colorlet{tabbest}{tempoNavy!22}   

\colorlet{inkrule}{tempoSlate!55}  
\colorlet{inkmuted}{tempoSlate}    

\definecolor{attrShade}{RGB}{240,243,247}
\definecolor{attrRule}{RGB}{170,178,190}
\definecolor{attrHead}{RGB}{232,239,248}
\definecolor{attrMacro}{RGB}{218,230,245}

\newcommand{\tabsizeBody}{\fontsize{9}{11}\selectfont}          
\newcommand{\tabsizeAppendix}{\fontsize{8.5}{10.5}\selectfont}  
\newcommand{\tabsizeSmall}{\small}
\newcommand{\tabsizeFootnote}{\footnotesize}
\newcommand{\tabsizeScript}{\scriptsize}

\newcommand{\tabcolsepX}{1.5pt}
\newcommand{\tabstretch}{1.13}
\newcommand{\tabextrarowheight}{1.3pt}
\newcommand{\tabruleheavy}{0.8pt}
\newcommand{\tabrulelight}{0.45pt}
\newcommand{\tabrulemid}{0.5pt}
\newcommand{\tabruleblock}{0.35pt}

\newcolumntype{L}[1]{>{\raggedright\arraybackslash}p{#1}}
\newcolumntype{R}{>{\raggedleft\arraybackslash}X}
\newcolumntype{V}{!{\color{attrRule}\vrule width \tabruleblock}}
\newcolumntype{W}[1]{!{\hspace{3pt}\color{attrRule}\vrule width #1\hspace{3pt}}}
\newcolumntype{S}[1]{>{\hsize=#1\hsize\raggedleft\arraybackslash}X}

\newcommand{\tabsetup}{%
  \setlength{\tabcolsep}{\tabcolsepX}%
  \renewcommand{\arraystretch}{\tabstretch}%
  \setlength{\extrarowheight}{\tabextrarowheight}%
  \setlength{\aboverulesep}{0pt}%
  \setlength{\belowrulesep}{0pt}%
  \arrayrulecolor{attrRule}%
}

\usepackage[pagebackref=false,breaklinks=true,colorlinks,
            citecolor=inkgraphite,
            linkcolor=inkblack,
            urlcolor=inkslate]{hyperref}
\usepackage{aliascnt}
\usepackage[capitalise,noabbrev]{cleveref}
\usepackage{url}
\usepackage{etoolbox}

\makeatletter
\@ifundefined{Hy@theorem@makelinktarget}{}{%
  \newcommand{\paper@theorem@refstepcounter}[2][]{%
    \@skiphyperreftrue
    \if\relax\detokenize{#1}\relax
      \refstepcounter{#2}%
    \else
      \refstepcounter[#1]{#2}%
    \fi
    \@skiphyperreffalse
    \hyper@makecurrent{#2}%
    \global\let\Hy@dth@currentHref\@currentHref
    \Hy@theorem@makelinktarget{\Hy@dth@currentHref}%
  }
  \patchcmd{\cref@thmoptarg}{\refstepcounter}{\paper@theorem@refstepcounter}{}%
    {\PackageError{paper}{Cannot patch cleveref theorem anchors}{Check the cleveref/amsthm integration.}}
  \patchcmd{\cref@thmnoarg}{\refstepcounter}{\paper@theorem@refstepcounter}{}%
    {\PackageError{paper}{Cannot patch amsthm theorem anchors}{Check the cleveref/amsthm integration.}}
}
\makeatother

\theoremstyle{plain}

\newaliascnt{proposition}{theorem}
\newtheorem{proposition}[proposition]{Proposition}
\aliascntresetthe{proposition}
\newaliascnt{lemma}{theorem}

\aliascntresetthe{lemma}
\newaliascnt{corollary}{theorem}

\aliascntresetthe{corollary}

\theoremstyle{definition}
\newaliascnt{definition}{theorem}

\aliascntresetthe{definition}
\newaliascnt{assumption}{theorem}

\aliascntresetthe{assumption}

\theoremstyle{remark}
\newaliascnt{remark}{theorem}

\aliascntresetthe{remark}

\renewcommand{\topfraction}{0.95}
\renewcommand{\bottomfraction}{0.3}
\renewcommand{\textfraction}{0.05}
\renewcommand{\floatpagefraction}{0.5}

\title{Text-Enhanced Mask Probability Optimization for Long-Horizon Span-to-Span Attribution}

\author{
\textbf{Zihan Gu}$^{1,2}$,  \textbf{Tianyi Ma}$^{4}$, \textbf{Hua Zhang}$^{1,2}$ , \textbf{Lulu Zhao}$^{3}$, \textbf{Wenbo Su}$^{3}$, \textbf{Yue Hu}$^{1,2}$ \\
  $^{1}$Institute of Information Engineering, Chinese Academy of Sciences; \\  $^{2}$School of Cyber Security, University of Chinese Academy of Sciences; \\ $^{3}$ Alibaba Group; $^{4}$Shanghai Jiaotong University. \\
  \texttt{\{guzihan\}@iie.ac.cn}
}

\begin{document}

\maketitle

\begin{abstract}
Auditing language models that answer from text far earlier in the sequence requires tracing a generated span to the earlier text it depends on, which may lie in a long prompt or in the response itself, far from the span being explained. We formulate this as \emph{long-horizon span-to-span attribution}: the effect of intervening on selected source spans on a fixed later target span, with all other recorded text held unchanged.
Propagation-based methods score sources from internal computation and need differentiable or architecture-specific access, while perturbation-based methods measure the target directly but face a combinatorial search whose cost grows with the source. We propose \textsc{TEMPO} (Text-Enhanced Mask Probability Optimization), a black-box method that optimizes a probabilistic mask over source units against the target's likelihood under sampled interventions and decodes the result into a complete ranking across deletion budgets. The decoder uses word and clause structure together with the learned mask probabilities, preserves the best searched set at the search budget, and issues no further model queries, so the number of forward passes is fixed regardless of input length or source--target distance. On four task families spanning retrieval, multi-hop reasoning, mathematical continuation with injected errors and counterfactual multiple choice, \textsc{TEMPO} attains the highest deletion AUC on every task and leads all macro-average faithfulness metrics against seven baselines, at lower cost than the strongest of them.
The experiments also show that faithfulness and recovery of annotated evidence diverge: the recall leader changes by task, and a query-matching variant of our pipeline raises reference recall while lowering deletion AUC, indicating that behavioral dependence and annotation agreement must be evaluated separately.
\end{abstract}


\section{Introduction}\label{sec:intro}
A language model’s output can depend on text far earlier in the sequence, whether supplied in the prompt or generated earlier in the response.
Auditing this process requires tracing a generated claim to the passages it depends on, or an unsafe agent action to the tool-returned text that influenced it~\citep{qi2024mirage,wang2025tracllm}.
Such dependence calls for a \emph{counterfactual} check: perturb a candidate source while holding the output under examination fixed, and measure how its likelihood changes.
This is the basis of perturbation-based \emph{faithfulness} evaluation, which tests whether an explanation identifies text that influences model behavior~\citep{deyoung2020eraser}.
\emph{Input attribution} addresses this need by identifying which parts of a model's input contribute to a specified output~\citep{cohenwang2024contextcite}.
In autoregressive sequence generation, the question becomes more local: a particular output span is conditioned on both the original input and the text generated before it.
We therefore focus on \emph{span-to-span attribution}, relating selected earlier source spans to a later target span by measuring the effect of source perturbations on the fixed target, with the remaining recorded text held unchanged.
The source may lie in the prompt or an earlier part of the response, and long inputs or outputs can separate it from the target by many tokens, giving rise to \emph{long-horizon span-to-span attribution}.

\begin{figure}[t]
\centering
\vspace*{-28pt}
\includegraphics[width=0.93\linewidth]{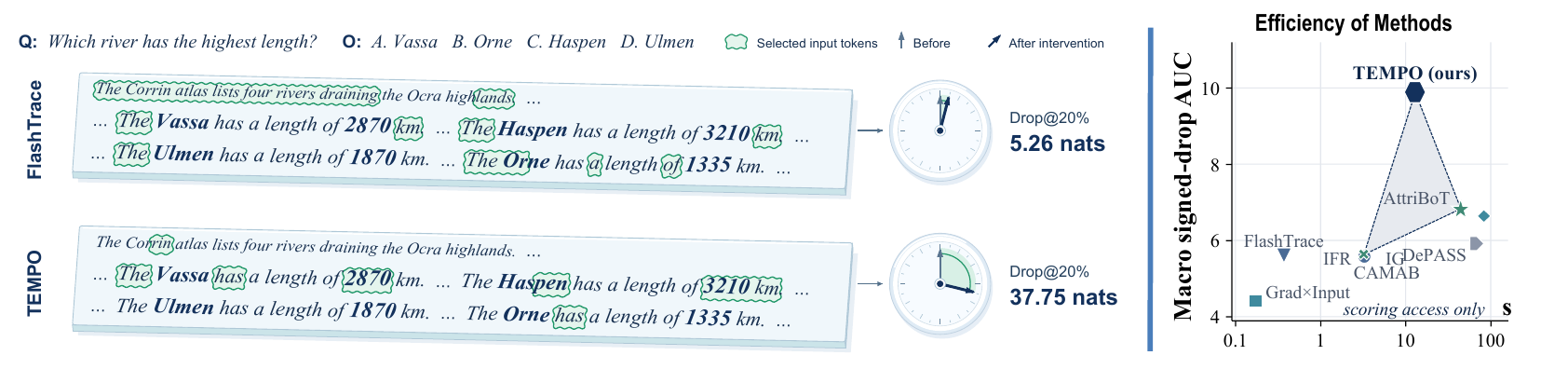}
\vspace{-5pt}
\caption{\textbf{\textsc{TEMPO} at a glance on Qwen3-8B.}
\emph{Left:} source tokens selected by FlashTrace and \textsc{TEMPO} at the same $20\%$ deletion budget on a river-length question.
Green outlines mark selected tokens; Drop@20\% measures the fall in the fixed answer's log-probability per target token, in nats.
\emph{Right:} four-task macro signed-drop AUC versus attribution time per input on a logarithmic time axis; higher is more faithful and farther left is faster.}
\vspace{-16pt}
\label{fig:intro}
\end{figure}

Existing attribution methods fall into two families.
\emph{Propagation-based} methods derive importance from the model's internal computation, through forward information flow or decomposition~\citep{ferrando2024information,hong2025depass} or backward gradient propagation~\citep{sundararajan2017axiomatic}; a few forward/backward passes score all source units at once, but forward-flow rules are tied to specific architectural components, gradient methods require differentiable access, and internal contribution or sensitivity scores need not predict the effect of finite interventions on groups of tokens~\citep{hase2021ood}.
Long horizons also amplify the memory cost of retaining activations, attention maps or pairwise contributions; FlashTrace mitigates this with span-wise aggregation and recursive attribution through intermediate generated text~\citep{pan2026flashtrace}, yet its cached attention maps remain quadratic in sequence length, with recomputation trading computation for memory.
\emph{Perturbation-based} methods instead probe the target score directly under source interventions and require only scoring access~\citep{covert2021explaining,cohenwang2024contextcite}.
Their difficulty is combinatorial: $n$ source units define $2^n$ masks, so practical methods rely on sampling or polynomial-query approximations such as $O(n)$ leave-one-out scoring and $O(n^2)$ greedy ranking~\citep{covert2021explaining,gu2026trace}, and cheap per-unit estimates miss the interactions that subset search captures at greater query cost~\citep{hase2021ood}.
TRACE offers a route through this trade-off in visual attribution by searching fixed-size binary masks with cross-entropy optimization~\citep{gu2026trace}, although it still relies on greedy rescoring and Greedy or PhaseWin continuation search to turn the selected set into a full ranking.
The open problem is to convert an efficient mask search into a faithful complete order for span-to-span attribution without further model queries.

Inspired by TRACE's mask-search approach~\citep{gu2026trace}, we propose \textsc{TEMPO} (Text-Enhanced Mask Probability Optimization), a black-box method for long-horizon span-to-span attribution.
We assign masking probabilities to source tokens and optimize them using changes in a fixed target span's likelihood under sampled perturbations.
Our aim is to convert this probabilistic mask into a competitive attribution ranking without additional model forward passes.
We therefore introduce \emph{text-enhanced decoding}, which uses word and clause boundaries as priors for organizing the mask probabilities.
The decoder groups neighboring tokens within these boundaries and orders the groups using aggregated mask probabilities, while preserving the best searched set at the search budget.
The result is a complete ranking across deletion budgets, obtained entirely from the search output and the source text.
\Cref{fig:intro} illustrates the resulting attribution and its cost on Qwen3-8B.
In the river-length example, \textsc{TEMPO} concentrates its selection on the numerical evidence, including the two competing lengths, and at the same $20\%$ deletion budget produces a fixed-answer log-probability drop roughly seven times that of FlashTrace.
The lead holds across all four task families, at lower cost than the strongest of them.

To assess faithfulness across diverse textual dependencies, we complement the NIAH retrieval and multi-hop settings studied in prior work~\citep{hsieh2024ruler,pan2026flashtrace} with two self-constructed diagnostics: mathematical continuation with injected errors and counterfactual multiple choice.
Together, these tasks cover distributed evidence, propagated errors, and isolated values whose modification changes the answer to a question.
Reference annotations identify supporting evidence or error sources, enabling a separate evaluation of evidence recovery.
On all four tasks, \textsc{TEMPO} outperforms all seven baselines on deletion AUC and leads every macro-average faithfulness metric.

Our experiments also expose a divergence between faithfulness and evidence recovery.
Information-flow attribution leads recall on retrieval and multi-hop tasks, whereas leave-one-out attribution leads on math and multiple choice; no evaluated method leads throughout.
A BM25 query-matching control that reranks \textsc{TEMPO}'s search output raises reference recall by $22\%$ while lowering deletion AUC by $21\%$.
This divergence suggests a challenge in transferring visual mask-search ideas to language: a few decisive tokens may carry a span's influence, so disrupting them can strongly affect target likelihood while recovering little of the annotated span.
Faithful attribution therefore requires evaluating behavioral dependence separately from agreement with reference evidence.

Our contributions are as follows.
\begin{itemize}[leftmargin=*,itemsep=0pt,topsep=0pt]
\item We formulate \emph{long-horizon span-to-span attribution} via source interventions with other text fixed, generalizing input attribution and separating source location from attribution granularity.
\item We propose \textsc{TEMPO}, combining probabilistic mask optimization with query-free \emph{text-enhanced decoding} to produce budget-nested rankings at a query cost independent of input length and source--target separation.
\item On four task families, \textsc{TEMPO} surpasses seven baselines on all macro-average faithfulness metrics, while the most faithful method is not the best localizer.
\end{itemize}
\section{Related Work}\label{sec:related}

\textbf{Attribution methods.}
For generated text, ContextCite fits a sparse surrogate to context ablations~\citep{cohenwang2024contextcite}, AttriBoT accelerates leave-one-out scoring~\citep{liu2025attribot}, and CAMAB searches subsets with Thompson sampling~\citep{pan2026camab}.
Internal attribution instead tracks information flow~\citep{ferrando2024information} or additive components~\citep{hong2025depass}, with FlashTrace extending tracing to multi-token targets and intermediate generated text~\citep{pan2026flashtrace}.
Beyond these estimators, optimized masks in vision~\citep{fong2017meaningful,fong2019extremal,gu2026trace} and learned rationales or sparse search in language~\citep{lei2016rationalizing,hase2021ood} cast explanation as subset selection.
Hierarchical text explanations further organize words and interactions into spans~\citep{chen2020hedge,jin2020hierarchical,tsang2020archipelago}.
\textsc{TEMPO} connects mask search with this structural perspective: its distinction from TRACE is the query-free conversion of the search output into a complete ranking that preserves the searched set.

\textbf{Attribution evaluation.}
Removal-based metrics assess behavioral dependence through comprehensiveness, sufficiency, or insertion/deletion curves~\citep{deyoung2020eraser,petsiuk2018rise,chan2022comparative}; context-attribution work uses changes in a fixed response's log-probability~\citep{cohenwang2024contextcite,liu2025attribot}.
Their interpretation depends on the intervention operator and the distribution shift induced by perturbation~\citep{hase2021ood,kamahi2024counterfactuals}.
Agreement with annotated rationales is a distinct criterion~\citep{deyoung2020eraser,jacovi2020towards}, and classification studies have shown that it can rank methods differently from behavioral tests~\citep{nguyen2018comparing,atanasova2020diagnostic}.
We follow this distinction by evaluating intervention effects and reference-evidence recovery separately.
\Cref{app:related} provides the broader research lineage and further evaluation caveats.

\section{Method}\label{sec:method}
\subsection{Problem setup}\label{sec:prelim}

Input attribution asks which parts of an input a fixed model output depends on.
In its token-level form it ranks input tokens, which in long-context settings may lie far from the output being explained.
We treat this setup as a special case of \emph{span-to-span attribution}: one selects source spans and a later target span in a recorded text and explains the target through interventions on the selected source text.
The formulation decouples the location of the source from the granularity at which it is attributed.

\textbf{Source and target selection.}
Let $f$ be a language model, and split a recorded transcript, with its tokens unchanged, into a prefix $x$ and a continuation $y$.
We select one or more \emph{source spans} in $x$ and a nonempty set $T$ of \emph{target} positions in $y$; every source precedes every target, and their separation is limited only by the model's context window.
The prefix may contain prompt text or earlier generated text, and the target may be a selected output span or the entire continuation.
The fixed target is scored by its mean log-probability under teacher forcing,
\begin{equation}
s_f(x,y,T)=\frac{1}{|T|}\sum_{t\in T}\log p_f\!\left(y_t \mid x, y_{<t}\right).
\label{eq:score}
\end{equation}
No token of $y$ is regenerated, and all text outside the selected source units is held fixed.
The selected source text is partitioned into \emph{intervention units} $U=\{u_1,\dots,u_n\}$ with token costs $c_i=|u_i|$; a set $A\subseteq U$ costs $c(A)=\sum_{u_i\in A}c_i$, and $C=c(U)$ denotes the total.
Ordinary input attribution corresponds to taking $x$ as the original prompt and selecting source spans within it; token-level attribution uses single-token units.
Taking $x$ to include an earlier part of the generated text yields attribution from that part to a later output span under the same score.
A unit is a single token unless the data declare an indivisible atom (e.g.\ a multi-token numeral); system prompts, chat templates and, where the task fixes them, questions and answer options are never perturbed.

\textbf{Intervention and attribution output.}
An \emph{intervention} $I(x,A)$ replaces every unit in $A$ by the padding token, preserving sequence length, positions and attention visibility; its effect on the target is
\begin{equation}
F(A)=s_f(x,y,T)-s_f\!\left(I(x,A),y,T\right),
\label{eq:effect}
\end{equation}
which may be negative and is in general neither monotone nor additive in $A$.
$F$ characterizes the model's behavior under this replacement protocol, and all statements below are relative to it.

An attribution method returns a permutation $\pi=(\pi_1,\dots,\pi_n)$ of $U$.
Under a budget $b$, the \emph{strict prefix} $P_\pi(b)=\{\pi_1,\dots,\pi_k\}$ is the longest initial segment with $c(\{\pi_1,\dots,\pi_k\})\le b$; all budgets therefore share one order and induce nested intervention sets.
This order is what we optimize and evaluate: score-based methods are ranked by their scores, and set-based methods must specify an order within and beyond the set.
A method is \emph{black-box} if it evaluates only \cref{eq:score} on modified inputs, without access to gradients, attention weights or internal states.

\textbf{Long-horizon attribution.}
The horizon is the distance between the selected source and target spans in the recorded token sequence.
A large separation may arise from a long input, a long generated response, or both: an input passage can be related to a late output span, and an earlier output span to a much later one.
Long-context input attribution is thus one instance of the problem; in the general framework both source and target locations vary, subject to their autoregressive order and the context window.
In every case the attribution question is the effect of intervening on the selected source units on the selected target, with the intervening text held fixed.

\subsection{\textsc{TEMPO}: Text-Enhanced Mask Probability Optimization}\label{sec:tempo}

\begin{figure}[t]
\vspace*{-24pt}
\centering
\includegraphics[width=\linewidth]{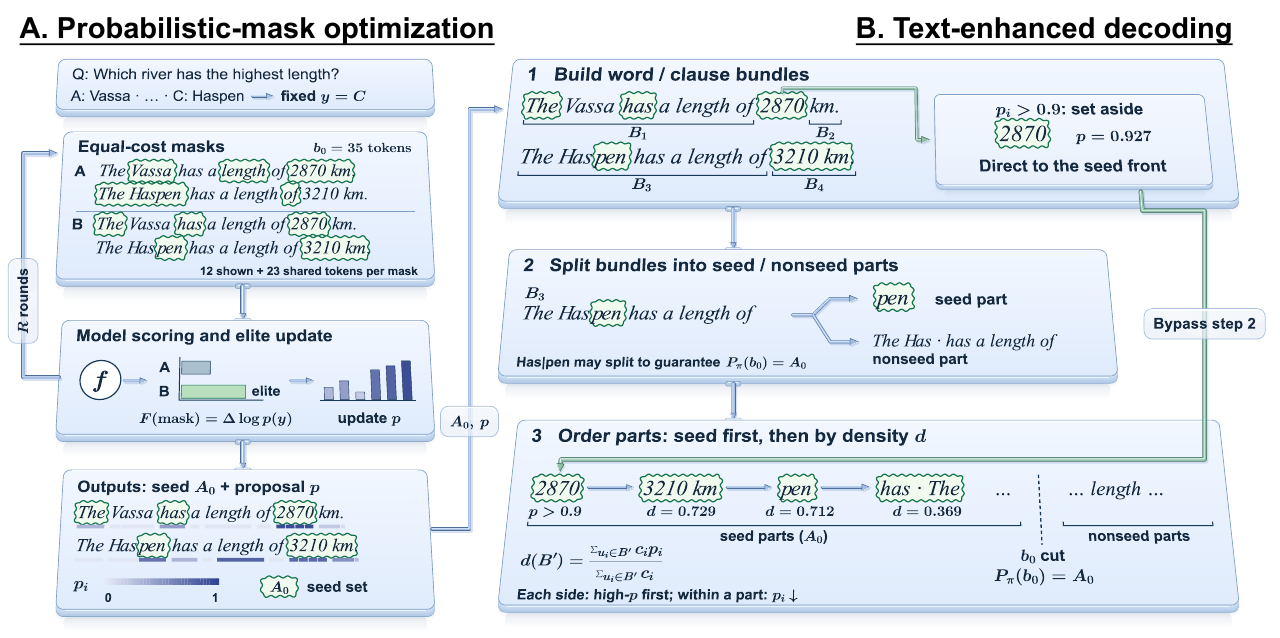}
\caption{\textbf{\textsc{TEMPO} on a multiple-choice input with fixed target $y=C$; boxed units are selected.}
\emph{A: probabilistic-mask optimization.}
Each round draws masks at budget $b_0$, scores each by the effect $F$ of \cref{eq:effect} in one forward pass, and moves the proposal weights toward the elite candidates, returning the anchor set $A_0$ and the weights $p$ (shading).
\emph{B: text-enhanced decoding}, with no further model queries.
(1)~Word and clause bundles are read off the text; (2)~each bundle is split into $B\cap A_0$ and $B\setminus A_0$; (3)~inside parts rank before outside parts, each block by proposal density $d$, so the $b_0$ cut recovers $A_0$ exactly.}
\label{fig:method}
\vspace{-6pt}
\end{figure}

\textsc{TEMPO} maps $(f,x,y,T,U)$ to a permutation $\pi$ in the two stages of \cref{fig:method}.
The \emph{search} stage (panel~A) spends the entire model-query budget on a probabilistic mask over $U$ at a fixed budget $b_0=\lfloor \rho_0 C\rfloor$ with $\rho_0=0.2$, uses only \cref{eq:effect}, and returns its best set $A_0$ with the final proposal weights $p\in[0,1]^n$.
The \emph{decoding} stage (panel~B) is query-free and uses the word and clause structure of the text to extend the search output to a complete ranking whose $b_0$-prefix is $A_0$ (\cref{prop:prefix}).

\textbf{Search.}
The search adapts TRACE~\citep{gu2026trace}, which optimizes a fixed-cardinality mask over superpixels with the cross-entropy method (CEM)~\citep{rubinstein1999cem,deboer2005cem}, to text intervention units.
Each unit $u_i$ carries a logit $\theta_i$ (initially $0$), and each round $r=0,\dots,R-1$ consists of two steps.
\emph{Sample and score.}
For each of $M$ candidates $j$ we draw independent noise $g_{j,i}\sim\mathrm{Gumbel}(0,1)$, form perturbed keys $z_{j,i}=\theta_i^{(r)}/\tau+g_{j,i}$, and traverse units in decreasing $z_{j,i}$, adding each unit that still fits within $b_0$; this yields the candidate $A_{r,j}$ (Gumbel-top-$k$ sampling~\citep{kool2019gumbeltopk} with unit costs), scored by one forward pass as $F(A_{r,j})$.
Because a skipped unit never fits later, every candidate is \emph{maximal feasible}: $c(A_{r,j})\le b_0<c(A_{r,j})+c_i$ for all $u_i\notin A_{r,j}$ (indivisible atoms may leave budget unspent); this ensures that placing the candidate first in the ranking recovers it under the evaluation's strict-prefix rule.
\emph{Update.}
The top $\lceil\eta M\rceil$ candidates form the elite multiset $\mathcal{E}_r$ with inclusion frequencies $e_i^{(r)}=|\mathcal{E}_r|^{-1}\sum_{j\in\mathcal{E}_r}\ind{u_i\in A_{r,j}}$, and each logit takes a damped step toward the logit of its smoothed frequency,
\begin{equation}
\tilde p_i^{(r)}=\clip_{[\epsilon,1-\epsilon]}\!\big((1-\lambda)\,e_i^{(r)}+\lambda\rho_0\big),
\quad
\theta_i^{(r+1)}=\clip_{[-L,L]}\!\big((1-\gamma)\,\theta_i^{(r)}+\gamma\logit\tilde p_i^{(r)}\big),
\label{eq:cem}
\end{equation}
with temperature $\tau$, smoothing $\lambda$, step $\gamma$ and clip bounds $\epsilon,L$ (\cref{app:cem-details}).
We use $R=5$, $M=32$ and $\eta=0.2$.
The reported implementation replaces the nominal shrinkage reference $\rho_0$ by the realized fraction $b_0/C$ (\cref{app:repro-tempo}).
The text instantiation differs from TRACE in two respects.
(i)~The objective is the \emph{necessity} effect $F$ on a fixed generated target, in place of a classifier sufficiency score.
(ii)~Both search artifacts are retained: the best scored candidate $A_0\in\argmax_{r,j}F(A_{r,j})$ and the final proposal weights $p_i=\sigma(\theta_i^{(R)})$.
They play complementary roles: $A_0$ is a verified budget set, whereas $p$ is an empirical proposal distribution shaped by the update rule.
Filling $b_0$ in decreasing $p_i$ need not reproduce $A_0$, and $p$ enters the decoder only as an ordering signal.

\textbf{Decoding.}
The search leaves the order open; the decoder fixes it from text structure alone (\cref{fig:method}B) in three steps, requiring only the public text.
\emph{Bundle.}
Word groups are recovered from Unicode character offsets and clause boundaries from punctuation and line breaks.
Walking the text in order, we greedily merge whole words within one clause into a \emph{bundle} of at most $8$ tokens; a word or atom longer than $8$ tokens is kept whole, so $8$ acts as an assembly threshold.
\emph{Split.}
Each bundle $B$ is split into an inside part $B\cap A_0$ and an outside part $B\setminus A_0$, with empty parts dropped; words may be split, but units never are, so an atom in $A_0$ stays whole.
\emph{Order.}
The ranking $\pi$ places the inside block before the outside block, and each block is ordered in two passes.
The first pass sorts the block by $p_i$ and fixes at its rank every unit with $p_i>0.9$ (the \emph{saturation rule}): a unit selected by nearly every elite candidate carries evidence that regrouping would dilute.
The second pass fills the remaining ranks with bundle parts $B'$ in decreasing proposal density
\begin{equation}
d(B')=\frac{\sum_{u_i\in B'}c_i\,p_i}{\sum_{u_i\in B'}c_i},
\label{eq:density}
\end{equation}
ordering units within a part by decreasing $p_i$ and breaking ties by original position; fixed units keep their first-pass rank and still count toward the density of their part.
Normalizing by cost makes the ordering cost-aware, and bundling by text structure keeps the units of one expression adjacent.

\begin{proposition}[Prefix preservation]\label{prop:prefix}
Let $A_0$ be maximal feasible at budget $b_0$ and let $\pi$ rank every unit of $A_0$ before every unit of $U\setminus A_0$. Then $P_\pi(b_0)=A_0$.
\end{proposition}
\noindent\emph{Proof.}
The first $|A_0|$ units of $\pi$ are $A_0$, whose initial segments all cost at most $c(A_0)\le b_0$, so the prefix takes them; the next unit $u_i\notin A_0$ satisfies $c(A_0)+c_i>b_0$ by maximality, so the prefix stops.

\noindent Both hypotheses hold by construction, so the decoder leaves the $b_0$ prefix unchanged; its effect lies in the order inside and beyond $A_0$ (the $b_0$ cut in \cref{fig:method}B).
The density rule is a deterministic heuristic; \cref{app:ablation} isolates its contribution by ordering the same search output without text structure, and \cref{app:priors} reports alternative decoders.
The cost of \textsc{TEMPO} is that of the search: decoding issues no forward pass and runs on the CPU in about $9$\,ms per input for Qwen3-8B.

\subsection{Implications for long-horizon span-to-span attribution}\label{sec:implications}

\textsc{TEMPO} applies one search and decoding procedure to every choice of source and target in the framework of \cref{sec:prelim}: $U$ fixes where interventions are allowed and $T$ fixes which output log-probabilities enter the objective, so moving from prompt-to-output attribution to attribution between two generated spans changes only these selections.
Each candidate is scored by a single teacher-forced forward pass directly at the target, with the intervening tokens held fixed and their hidden states recomputed, so distant and nearby pairs share the same objective and no intermediate scores or regeneration are needed.
The search issues at most $RM$ candidate scores plus one shared reference, a budget independent of input length and source--target separation.

Within a round, candidates are independent given $\theta^{(r)}$ and can be scored in parallel, so with batch size $m\le M$ the search takes at most $R\lceil M/m\rceil$ forward batches plus the reference, and $R$ batches when all candidates fit in memory; sequence length affects only the cost per batch.
The decoder then extends the searched set to a complete order over the source units, preserving $A_0$ at $b_0$ by \cref{prop:prefix} and ordering the rest from text structure without further model queries, so one source--target query yields a budget-nested attribution at no additional cost.

\section{Experiments}\label{sec:exp}
Two questions organize this section, and its subsections answer them in turn: what the method achieves under a shared protocol, and how that achievement relates to agreement with reference evidence. Three ablations then follow in Section 4.4.

\textbf{RQ1}: Does \textsc{TEMPO} achieve higher deletion faithfulness than information-flow, gradient, decomposition and perturbation baselines under one intervention protocol?

\textbf{RQ2}: Does a larger deletion effect coincide with better recovery of reference evidence?

\subsection{Setup}\label{sec:setup}

\textbf{Model and baselines.}
We run every attribution method on one model, Qwen3-8B~\citep{yang2025qwen3} (bf16, greedy decoding, thinking disabled).
We compare seven baselines that span four families: information flow (IFR~\citep{ferrando2024information}, FlashTrace~\citep{pan2026flashtrace}), gradients (Grad$\times$Input~\citep{ancona2018towards}, IG~\citep{sundararajan2017axiomatic}), decomposition (DePASS~\citep{hong2025depass}) and perturbation (AttriBoT~\citep{liu2025attribot}, CAMAB~\citep{pan2026camab}), configured as in \cref{app:setup} and \cref{app:implementation} (baseline implementations and hyper-parameters).
\textbf{Data.}
We use four task families, which probe retrieval (NIAH), multi-span composition (multi-hop QA), reasoning-chain error origin (math, with an injected misleading prefix) and counterfactual dependence (MCQ), each with reference evidence defined by construction (480 inputs from 290 source problems; their sources and construction are in \cref{app:setup}).
\textbf{Metrics.}
We measure four metrics: faithfulness, the signed-drop AUC of $F(P_\pi(b))$ over 20 budgets and $\mathrm{D}@k\%$; and localization, $\mathrm{R}@20\%$ and the span-balanced $\mathrm{SB}\alpha\text{-NDCG}@10$ against reference evidence (\cref{app:metrics}, \cref{app:auc_diagnostics}). All methods share one intervention protocol (\cref{app:setup}).

\subsection{Main result: deletion faithfulness (RQ1)}\label{sec:main}
We compare \textsc{TEMPO} with the seven baselines of \cref{sec:setup} on Qwen3-8B across the four task families, all under one intervention protocol.
\Cref{tab:main} carries the deletion-faithfulness side of that comparison, per task and as the four-task macro average, together with attribution time.

\textsc{TEMPO} leads every faithfulness column in each task block and in the macro, which weights each task equally. On every macro metric the strongest baseline is AttriBoT; against it the AUC is $46.1\%$ higher and the fixed-budget drops are higher still.
The paired macro AUC difference against AttriBoT is $+3.16$ (95\% paired bootstrap CI $[2.75,\,3.58]$) and the Drop@10/20/30\% differences are $+4.36$ $[3.73,\,5.01]$, $+6.72$ $[6.04,\,7.44]$ and $+5.58$ $[4.93,\,6.24]$. Every interval comes from the same procedure, a paired bootstrap that resamples source problems (\cref{app:setup}). The other four baselines with a reported interval have a lower AUC than AttriBoT.
\textsc{TEMPO}'s decoded ordering beats the search-only ordering for all four search seeds (\cref{app:seeds} lists the per-seed values).

Three further checks support this result.
First, \textsc{TEMPO} returns one ordering for the whole deletion range. The same ranking gives the curve at every budget, without further model queries, and the $20\%$ budget the search works at is one point on it.
Second, the size of the lead depends on the task, widest on MCQ and narrowest on math, where the spread across methods is $0.19$ nats per token and the lead is $0.629$ against $0.605$ for DePASS (\cref{app:pertask}, \cref{app:math}).
Third, the lead holds on held-out sources. The extension set removes every input whose source problem was used to select the decoder, and on it the macro AUC is $9.92$ against $6.84$ for the strongest baseline, a paired difference of $+3.08$ $[2.62,\,3.56]$ (\cref{app:extension}).
Because \textsc{TEMPO} searches with the same intervention that the evaluation applies, its objective and the metric are aligned by design.
The cost is $12.9$\,s per input (last column of \cref{tab:main}), $3.4$--$6.5\times$ less than the AttriBoT, DePASS and IG implementations it beats (\cref{app:efficiency}).
Under one intervention protocol, \textsc{TEMPO} therefore achieves higher deletion faithfulness than the information-flow, gradient, decomposition and perturbation baselines, on every task and in the four-task macro.

\begin{table}[t]
\vspace*{-22pt}
\centering
\caption{\textbf{Deletion faithfulness and attribution time on Qwen3-8B.}
Per-task results and the four-task macro average; D@$k$ denotes deletion drop at a $k\%$ budget and time is in seconds; higher AUC and D@$k$ are better and lower time is better; best values in each column are bold.}
\label{tab:main}

\begingroup
\tabsizeBody
\tabsetup

\begin{tabularx}{\linewidth}{L{47pt} V RRR V RRR V RRR V RRR}
\toprule[\tabruleheavy]
 & \multicolumn{3}{cV}{\cellcolor{attrHead}\textbf{NIAH}}
 & \multicolumn{3}{cV}{\cellcolor{attrHead}\textbf{Multi-hop}}
 & \multicolumn{3}{cV}{\cellcolor{attrHead}\textbf{Math}}
 & \multicolumn{3}{c}{\cellcolor{attrHead}\textbf{MCQ}} \\
Method
 & AUC & D@20 & Time
 & AUC & D@20 & Time
 & AUC & D@20 & Time
 & AUC & D@20 & Time \\
\midrule[\tabrulelight]

IFR
 & 6.36 & 6.74 & 2.84
 & 11.79 & 12.71 & 0.23
 & 0.592 & 0.462 & 9.87
 & 3.58 & 2.10 & 0.15 \\

FlashTrace
 & 6.18 & 6.53 & 0.67
 & 11.91 & 12.38 & 0.18
 & 0.597 & 0.490 & 0.29
 & 3.77 & 3.28 & 0.35 \\

Grad$\times$Input
 & 5.36 & 4.55 & \textbf{0.33}
 & 7.07 & 6.74 & \textbf{0.11}
 & 0.442 & 0.266 & \textbf{0.12}
 & 4.77 & 4.57 & \textbf{0.10} \\

IG
 & 6.98 & 7.13 & 198.7
 & 12.63 & 13.82 & 38.0
 & 0.592 & 0.491 & 38.5
 & 6.34 & 7.71 & 57.6 \\

DePASS
 & 7.06 & 7.48 & 244.4
 & 12.37 & 13.51 & 9.45
 & 0.605 & 0.541 & 16.6
 & 3.65 & 4.10 & 5.84 \\

AttriBoT
 & 6.65 & 6.63 & 162.2
 & 9.08 & 8.50 & 6.10
 & 0.571 & 0.502 & 5.22
 & 11.08 & 14.45 & 3.85 \\

CAMAB
 & 6.59 & 6.72 & 6.06
 & 11.57 & 12.53 & 2.16
 & 0.538 & 0.399 & 2.47
 & 3.87 & 2.62 & 2.15 \\

\midrule[\tabruleblock]
\rowcolor{attrShade}
\textbf{TEMPO}
 & \textbf{8.00} & \textbf{9.59} & 24.4
 & \textbf{14.04} & \textbf{18.52} & 8.68
 & \textbf{0.629} & \textbf{0.639} & 9.91
 & \textbf{17.33} & \textbf{28.23} & 8.56 \\
\bottomrule[\tabruleheavy]
\end{tabularx}

\vspace{3pt}

\begin{tabularx}{\linewidth}{L{47pt} V RRRRR W{0.5pt} L{47pt} V RRRRR}
\toprule[\tabruleheavy]
 & \multicolumn{11}{c}{%
  \cellcolor{attrHead}\textbf{Four-task macro}} \\

Method & AUC & D@10 & D@20 & D@30 & Time
& Method & AUC & D@10 & D@20 & D@30 & Time \\
\midrule[\tabrulelight]

IFR
& 5.58 & 5.44 & 5.50 & 5.69 & 3.27
& DePASS
& 5.92 & 6.55 & 6.41 & 6.19 & 69.1 \\

FlashTrace
& 5.61 & 5.54 & 5.67 & 6.00 & 0.37
& AttriBoT
& 6.84 & 7.81 & 7.52 & 7.50 & 44.3 \\

Grad$\times$Input
& 4.41 & 3.40 & 4.03 & 4.35 & \textbf{0.17}
& CAMAB
& 5.64 & 4.58 & 5.57 & 5.68 & 3.21 \\

IG
& 6.64 & 7.00 & 7.29 & 7.45 & 83.2
& \cellcolor{attrShade}\textbf{TEMPO}
& \cellcolor{attrShade}\textbf{10.00}
& \cellcolor{attrShade}\textbf{12.17}
& \cellcolor{attrShade}\textbf{14.24}
& \cellcolor{attrShade}\textbf{13.08}
& \cellcolor{attrShade}12.9 \\

\bottomrule[\tabruleheavy]
\end{tabularx}
\endgroup
\end{table}
\subsection{Faithfulness and localization diverge (RQ2)}\label{sec:localization}

We next ask whether the same rankings recover the annotated evidence.
\Cref{tab:localization} gives this comparison for the three methods we discuss (FlashTrace, AttriBoT and \textsc{TEMPO}); \cref{tab:pertask} gives all eight methods with the remaining budgets.

\begin{table}[htbp]
\centering
\caption{\textbf{Agreement with reference annotations on Qwen3-8B.}}
\label{tab:localization}
\begingroup
\tabsizeSmall
\tabsetup
\begin{tabularx}{0.93\linewidth}{L{47pt} V RRRR V RRRR}
\toprule[\tabruleheavy]
 & \multicolumn{4}{cV}{\cellcolor{attrHead}\textbf{Recall@20\%$\uparrow$}} & \multicolumn{4}{c}{\cellcolor{attrHead}\textbf{SB$\alpha$-NDCG@10$\uparrow$}} \\
Method & NIAH & Multi-hop & Math & MCQ & NIAH & Multi-hop & Math & MCQ \\
\midrule[\tabrulelight]
FlashTrace & 0.849 & 0.488 & 0.326 & 0.027 & 0.999 & 0.533 & 0.175 & 0.000 \\
AttriBoT & 0.543 & 0.452 & \textbf{0.375} & \textbf{0.722} & 0.998 & \textbf{0.593} & \textbf{0.256} & \textbf{0.672} \\
\rowcolor{tabfocus}
\textsc{TEMPO} & 0.273 & 0.249 & 0.254 & 0.656 & 0.469 & 0.342 & 0.189 & 0.656 \\
\bottomrule[\tabruleheavy]
\end{tabularx}
\endgroup
\vspace{2pt}
\end{table}

\textsc{TEMPO} does not lead here. The leading method depends on the task, and NDCG and recall disagree with each other.
On NIAH the information-flow methods recover the needle almost completely while \textsc{TEMPO} does not; on multi-hop IFR leads recall and AttriBoT leads NDCG; on math and MCQ AttriBoT leads both, with \textsc{TEMPO} second on MCQ (\cref{app:pertask}, \cref{app:mcq}).
The most faithful method is not the best localizer, and the best-localizing method changes with the task, with the math effects an order of magnitude smaller than the rest (\cref{tab:pertask}).

Recall scores coverage of the annotated evidence, not the tokens the answer depends on.
On NIAH the same question is paired with a short and a long needle, so only the size of the annotated evidence changes.\label{sec:needle}
The faithfulness ranking is the same for both, while recall falls for every method as the needle grows, so no method leads recall consistently (\cref{app:needle}).

Information-flow scores follow the route a token feeds, so tokens of the same kind score alike; this prior matches whole-sentence annotations, and FlashTrace is ahead of \textsc{TEMPO} on the NIAH needle and multi-hop support sentences while its recall collapses on math and MCQ (\cref{tab:localization}).
Where the answer turns on a single edited value, one span at a time is the right unit. AttriBoT, whose leave-one-out scoring isolates single spans, leads recall on math and MCQ, whereas ours is token-padding leave-one-out (\cref{app:implementation}, which contrasts the two units).
Annotation type decides the leader. Whole-sentence and dispersed-support annotations on NIAH and multi-hop favor information-flow scores; key-value and local-error annotations on math and MCQ favor span-level leave-one-out.

The evidence a response depends on is discrete, so flipping the response requires breaking a few tokens rather than removing many.
Accordingly, spreading the same deletion mass over several key sentences moves the decision more than concentrating it on fewer, which is what the bundle-density ordering of \cref{sec:tempo} does (\cref{tab:ablation}, \cref{sec:ablations}).

We next ask how the two metrics respond when only the decoder changes. We keep \textsc{TEMPO}'s search output and replace its ordering rule with query matching.\label{sec:control}
With the question as query and the perturbable sentences as documents, the proposal weights are re-ranked by the rule of \cref{eq:bm25}.
The re-ranking rule replaces the proposal weights by
\vspace*{-3pt}
\begin{equation}
\vspace*{-6pt}
p_i'=p_i+0.3\,\max\!\big(\max_j p_j-\min_j p_j,\;0.05\big)\,h_i,
\label{eq:bm25}
\end{equation}
with BM25 parameters $k_1=1.2$ and $b=0.75$~\citep{robertson2009bm25}, sentence scores normalized to $h_i\in[0,1]$, and the anchor-set constraint released so that the $b_0$-prefix may change.
The control uses fixed parameters for every task, sees no annotations and queries the model no further. It serves as an analysis instrument.

\begin{figure}[t!]
\centering
\vspace*{-22pt}
\includegraphics[width=0.93\linewidth]{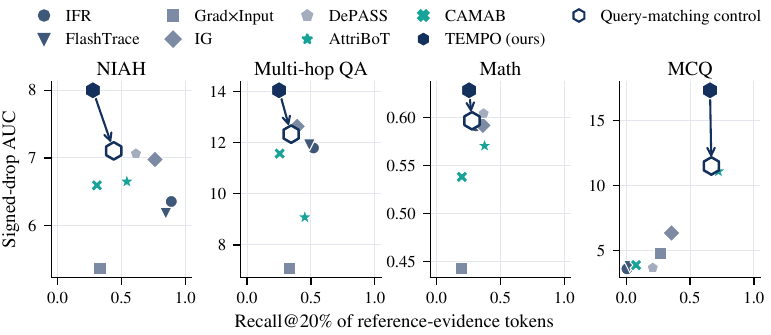}
\vspace{-4pt}
\caption{\textbf{Faithfulness against localization per task on Qwen3-8B.}}
\label{fig:scatter}
\vspace{-4pt}
\end{figure}

\Cref{fig:scatter} plots faithfulness against localization per task for every method, with the arrow from \textsc{TEMPO} to the control, and \cref{tab:axes} tabulates the plotted coordinates.
Re-ranking toward sentences that match the question lexically raises Recall@20\% by $22\%$ and SB$\alpha$-NDCG@10 by $36\%$, and lowers the AUC by $21\%$ and Drop@20\% by $10\%$, every reported interval excluding zero (\cref{tab:control}, \cref{fig:scatter}).
The decoder of the control optimizes lexical overlap between a unit and the question, so it moves the deleted set toward question-matching sentences and spreads it across more sentences, which raises agreement with reference evidence and lowers the deletion effect.
The two objectives therefore pull the same search output in opposite directions.

\begin{table}[htbp]
\centering
\caption{\textbf{Query-matching control against \textsc{TEMPO} of four-task macro.}}
\label{tab:control}
\small
\begin{tabular}{l|c|c|c}
\toprule
Metric & \textsc{TEMPO} & Query-matching control & $\Delta$ [95\% CI] \\
\midrule
AUC$\uparrow$ & 9.99 & 7.88 & $-2.12$ $[-2.39,\,-1.86]$ \\
Drop@20\%$\uparrow$ & 14.24 & 12.80 & $-1.44$ $[-1.64,\,-1.24]$ \\
Recall@20\%$\uparrow$ & 0.360 & 0.439 & $+0.080$ $[+0.068,\,+0.092]$ \\
SB$\alpha$-NDCG@10$\uparrow$ & 0.420 & 0.571 & $+0.151$ \\
\bottomrule
\end{tabular}
\end{table}

Together, the two parts answer RQ2 negatively. A larger deletion effect does not coincide with better recovery of reference evidence on these tasks, since no method is uniformly best against the annotations and re-ranking the same search output toward question-matching sentences raises that agreement while lowering the deletion effect.
The two evaluation objectives therefore diverge.

\subsection{Ablations: decoder ordering, model and target type}\label{sec:ablations}

\textbf{Ablation 1: decoder ordering.}
The reported time covers both search and decoding, and the decoder acts only on the order in which units are deleted.
Because it leaves the $b_0$-prefix at $A_0$ (\cref{sec:tempo}), ordering the same search output without text structure changes only the curve between budgets.

\begin{figure}[t]
\centering
\vspace{-24pt}
\includegraphics[width=0.9\linewidth]{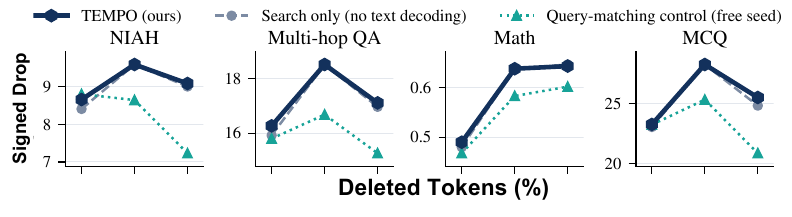}
\vspace{-10pt}
\caption{\textbf{Comparison of different decoding designs on Qwen3-8B.}}
\label{fig:ablation}
\vspace{-4pt}
\end{figure}

The macro AUC falls from $10.00$ to $9.00$ (paired difference $+1.00$ $[0.81,\,1.20]$, per-task values in \cref{tab:ablation}), with identical Drop@20\% and Recall@20\% on every input and the gain largest on MCQ and smallest on math.
At the other budgets the decoder is ahead on Qwen3-8B on every task except math at $30\%$, where the two are within $0.003$.
\Cref{fig:ablation} plots the signed drop of the search-only ordering, \textsc{TEMPO} and the query-matching control of \cref{sec:control} at the $10\%$, $20\%$ and $30\%$ budgets on Qwen3-8B. The search-only ordering and \textsc{TEMPO} coincide at $20\%$ by construction, whereas the control releases the anchor set and so changes the $20\%$ set.

\textbf{Ablation 2: the model.}
Qwen3-8B supports all four baseline families; to ask whether the advantage survives another architecture, we repeat the comparison on Qwen3.5-9B, which interleaves 24 gated delta-rule layers with 8 full-attention layers.
Only model-agnostic methods can run there, because the information-flow and decomposition baselines are defined over softmax attention (\cref{sec:related}) and IG exceeds the memory available at these input lengths.
The comparison therefore covers the methods in \cref{tab:qwen35} on the same NIAH, multi-hop and math inputs, with frozen hyper-parameters and the protocol of \cref{sec:setup} (\cref{app:implementation} gives the configurations).

Results are a three-task macro over the 336 faithfulness inputs of NIAH, multi-hop and math, not numerically comparable to the four-task macro of \cref{tab:main} (\cref{tab:qwen35}).
\textsc{TEMPO} keeps its lead over the three model-agnostic baselines in every column of \cref{tab:qwen35}, with the largest margins at the fixed budgets, so the faithfulness advantage of \cref{tab:main} survives the change of architecture.

\begin{table}[htbp]
\centering
\caption{\textbf{Three-task macro on Qwen3.5-9B.}}
\label{tab:qwen35}
\scriptsize
\setlength{\tabcolsep}{3.5pt}
\begin{tabular}{lccccccc}
\toprule
Method & AUC$\uparrow$ & D@10\%$\uparrow$ & D@20\%$\uparrow$ & D@30\%$\uparrow$ & R@20\%$\uparrow$ & NDCG@10$\uparrow$ & Time (s)$\downarrow$ \\
\midrule
Grad$\times$Input \citep{ancona2018towards} & 2.79 & 1.44 & 1.84 & 2.24 & 0.292 & 0.261 & \textbf{0.80} \\
AttriBoT \citep{liu2025attribot} & 3.22 & 2.74 & 2.77 & 2.97 & \textbf{0.567} & \textbf{0.644} & 88.4 \\
CAMAB \citep{pan2026camab} & 3.66 & 2.99 & 3.36 & 3.64 & 0.287 & 0.316 & 6.67 \\
\midrule
\rowcolor{tabfocus} \textsc{TEMPO} & \textbf{3.90} & 3.87 & \textbf{4.30} & \textbf{4.08} & 0.293 & 0.356 & 26.8 \\
\bottomrule
\end{tabular}
\end{table}

\textbf{Ablation 3: the target type.}
The main experiments attribute the tokens of a generated response; here the target is a whole generated program instead.
We attribute complete generated programs on Exercism Python tasks, using the pass-filtered single-generation protocol of FlashTrace~\citep{pan2026flashtrace} on our own exercise pool. A single greedy generation per task passed all reference tests for 48 of 140 exercises, and those whole programs are attributed with the entire generated program as the target.\label{sec:code}
There is no reference evidence for code, so only faithfulness is reported (\cref{tab:code}).
These 48 tasks are the pass-filtered subset of the 140-exercise pool, and \textsc{TEMPO} has the highest AUC on them, $0.713$ against $0.684$ for FlashTrace, with the widest margins at fixed budgets (Drop@20\% $0.891$ vs.\ $0.568$ for the best baseline).
With 48 inputs the AUC interval against FlashTrace includes zero and that against AttriBoT does not; the intervals themselves are in \cref{app:code}.

\begin{table}[htbp]
\centering
\caption{\textbf{Code generation on Qwen3-8B.}}
\label{tab:code}
\scriptsize
\begin{tabular}{lccccc}
\toprule
Method & AUC$\uparrow$ & Drop@10\%$\uparrow$ & Drop@20\%$\uparrow$ & Drop@30\%$\uparrow$ & Time (s)$\downarrow$ \\
\midrule
IFR \citep{ferrando2024information} & 0.681 & 0.454 & 0.568 & 0.616 & 11.5 \\
FlashTrace \citep{pan2026flashtrace} & 0.684 & 0.451 & 0.543 & 0.626 & 0.29 \\
Grad$\times$Input \citep{ancona2018towards} & 0.371 & 0.173 & 0.225 & 0.303 & 0.29 \\
DePASS \citep{hong2025depass} & 0.609 & 0.427 & 0.484 & 0.527 & 46.8 \\
AttriBoT \citep{liu2025attribot} & 0.516 & 0.433 & 0.464 & 0.492 & 27.8 \\
CAMAB \citep{pan2026camab} & 0.597 & 0.327 & 0.474 & 0.577 & 2.96 \\
\midrule
\rowcolor{tabfocus} \textsc{TEMPO} & \textbf{0.713} & \textbf{0.686} & \textbf{0.891} & \textbf{0.874} & 11.9 \\
\bottomrule
\end{tabular}
\end{table}

\section{Conclusion}\label{sec:conclusion}
We introduced \textsc{TEMPO} for long-horizon span-to-span attribution, measuring how interventions on earlier text affect a fixed target while holding the remaining transcript unchanged.
By combining probabilistic mask search with text-enhanced decoding, \textsc{TEMPO} turns a search at one budget into a complete ranking without additional model queries, preserving the best searched set at that budget.
Across four task families on Qwen3-8B, it outperforms seven baselines on all macro-average faithfulness metrics.
However, a query-matching control improves evidence recall while weakening deletion effects, showing that behavioral dependence and annotation agreement are distinct evaluation objectives.
Together, these findings support using text structure to extend a limited intervention search and call for exploring better attribution targets and intervention methods.


\section*{AI Use Statement}

We have not used generative AI tools for any of the tasks with required disclosure, and we used them for the tasks with recommended disclosure: to edit this paper for readability, to suggest its structure, to format references, and to check its internal numerical and terminological consistency against the released summary data and the plotting scripts.
We have reviewed all AI-assisted work: every edit was checked against the original text, and every numerical claim was checked against the source data.
We take responsibility for the final content of this work, including text, claims and artifacts produced with the aid of generative AI.

\section*{Reproducibility Statement}

We give the attribution protocol, the metric definitions and the implementation details, including baseline configurations and the hyper-parameters of \textsc{TEMPO}, in \cref{app:setup}, \cref{app:metrics} and \cref{app:implementation}.
Per-task results, the held-out extension set, the search-seed sweep and per-task timings are in \cref{app:pertask}, \cref{app:extension}, \cref{app:seeds} and \cref{app:efficiency}.
The summary data behind the main results table, the per-task table, the needle split, the decoder ablation, the Qwen3.5-9B macro and the control table, together with the plotting and consistency-checking scripts used to verify those numbers and to draw the figures from them, are included in the supplementary material.
The four task families and their per-input annotations are released as \textsc{attr-bench}.
The code-generation, extension-set, seed-stability, Llama timing and MCQ-variant tables report further measurements that are not accompanied by their raw outputs.

\section*{Ethics Statement}

This work attributes fixed model responses over public models and public benchmark data, and involves no human subjects.
Attribution that identifies which part of a prompt a response depended on also identifies which part of a prompt can be used to steer a model, which is the security question we raise in \cref{sec:intro}.



\bibliographystyle{paperstyle}
\bibliography{references,materials/background/background}

@inproceedings{cohenwang2024contextcite,
  title={{ContextCite}: Attributing Model Generation to Context},
  author={Cohen-Wang, Benjamin and Shah, Harshay and Georgiev, Kristian and Madry, Aleksander},
  booktitle={Advances in Neural Information Processing Systems (NeurIPS)},
  year={2024},
  note={arXiv:2409.00729}
}

@inproceedings{qi2024mirage,
  title={Model Internals-based Answer Attribution for Trustworthy Retrieval-Augmented Generation},
  author={Qi, Jirui and Sarti, Gabriele and Fern{\'a}ndez, Raquel and Bisazza, Arianna},
  booktitle={Proceedings of EMNLP},
  year={2024},
  note={arXiv:2406.13663}
}

@inproceedings{wang2025tracllm,
  title={{TracLLM}: A Generic Framework for Attributing Long Context {LLMs}},
  author={Wang, Yanting and Zou, Wei and Geng, Runpeng and Jia, Jinyuan},
  booktitle={USENIX Security Symposium},
  year={2025},
  note={arXiv:2506.04202}
}

@inproceedings{hsieh2024ruler,
  title={{RULER}: What's the Real Context Size of Your Long-Context Language Models?},
  author={Hsieh, Cheng-Ping and Sun, Simeng and Kriman, Samuel and Acharya, Shantanu and Rekesh, Dima and Jia, Fei and Zhang, Yang and Ginsburg, Boris},
  booktitle={Conference on Language Modeling (COLM)},
  year={2024},
}

@inproceedings{turpin2023dont,
  title={Language Models Don't Always Say What They Think: Unfaithful Explanations in Chain-of-Thought Prompting},
  author={Turpin, Miles and Michael, Julian and Perez, Ethan and Bowman, Samuel R.},
  booktitle={Advances in Neural Information Processing Systems (NeurIPS)},
  year={2023},
  note={arXiv:2305.04388}
}

@inproceedings{liu2025attribot,
  title={{AttriBoT}: A Bag of Tricks for Efficiently Approximating Leave-One-Out Context Attribution},
  author={Liu, Fengyuan and Kandpal, Nikhil and Raffel, Colin},
  booktitle={International Conference on Learning Representations (ICLR)},
  year={2025},
  note={arXiv:2411.15102}
}

@inproceedings{pan2026camab,
  title={Context attribution with multi-armed bandit optimization},
  author={Pan, Deng and Murugesan, Keerthiram and Hua, Ting and Moniz, Nuno and Chawla, Nitesh V},
  booktitle={Findings of the Association for Computational Linguistics: ACL 2026},
  pages={11651--11662},
  year={2026}
}

@inproceedings{paes2025mexgen,
  title={Multi-Level Explanations for Generative Language Models},
  author={Paes, Lucas Monteiro and Wei, Dennis and Do, Hyo Jin and others},
  booktitle={Proceedings of ACL},
  year={2025},
  note={arXiv:2403.14459}
}

@article{enouen2023textgenshap,
  title={{TextGenSHAP}: Scalable Post-hoc Explanations in Text Generation with Long Documents},
  author={Enouen, James and Nakhost, Hootan and Ebrahimi, Sayna and Arik, Sercan O. and Liu, Yan and Pfister, Tomas},
  journal={arXiv preprint arXiv:2312.01279},
  year={2023}
}

@article{basu2026ice,
  title={{ICE}: Intervention-Consistent Explanation Evaluation with Statistical Grounding for {LLMs}},
  author={Basu, Abhinaba and Chakraborty, Pavan},
  journal={arXiv preprint arXiv:2603.18579},
  year={2026}
}

@article{trinh2026knows,
  title={How Context Attribution Handles What the Model Already Knows},
  author={Trinh, Quoc-Huy and Zhu, Lin and Szyller, Sebastian},
  journal={arXiv preprint arXiv:2607.23804},
  year={2026}
}

@inproceedings{achtibat2024attnlrp,
  title={{AttnLRP}: Attention-Aware Layer-Wise Relevance Propagation for Transformers},
  author={Achtibat, Reduan and Hatefi, Sayed Mohammad Vakilzadeh and Dreyer, Maximilian and Jain, Aakriti and Wiegand, Thomas and Lapuschkin, Sebastian and Samek, Wojciech},
  booktitle={Proceedings of ICML, PMLR 235},
  year={2024},
  note={arXiv:2402.05602}
}

@article{pan2026flashtrace,
  title={Towards Long-Horizon Interpretability: Efficient and Faithful Multi-Token Attribution for Reasoning {LLMs}},
  author={Pan, Wenbo and Liu, Zhichao and Wang, Xianlong and Yu, Haining and Jia, Xiaohua},
  journal={arXiv preprint arXiv:2602.01914},
  year={2026},
  note={ICML 2026}
}

@article{ali2024hidden,
  title={The Hidden Attention of {Mamba} Models},
  author={Ali, Ameen and Zimerman, Itamar and Wolf, Lior},
  journal={arXiv preprint arXiv:2403.01590},
  year={2024}
}

@inproceedings{jafari2024mambalrp,
  title={{MambaLRP}: Explaining Selective State Space Sequence Models},
  author={Rezaei Jafari, Farnoush and Montavon, Gr{\'e}goire and M{\"u}ller, Klaus-Robert and Eberle, Oliver},
  booktitle={Advances in Neural Information Processing Systems (NeurIPS)},
  year={2024},
  note={arXiv:2406.07592}
}

@article{borobia2026component,
  title={Component Ablation for Efficient Hybrid Language Model Architectures: Performance, Resilience, and Compression Implications},
  author={Borobia, Hector and Segu{\'\i}-Mas, Elies and Tormo-Carb{\'o}, Guillermina},
  journal={arXiv preprint arXiv:2603.22473},
  year={2026}
}

@article{afendulev2026hybrid,
  title={What Attention Recalls and Recurrence Controls in Hybrid Language Models},
  author={Afendulev, Kirill and Dontsov, Alexey and Tutubalina, Elena and Korznikov, Anton},
  journal={arXiv preprint arXiv:2609.04434},
  year={2026}
}

@inproceedings{edin2025naopc,
  title={Normalized {AOPC}: Fixing Misleading Faithfulness Metrics for Feature Attribution Explainability},
  author={Edin, Joakim and Motzfeldt, Andreas Geert and Christensen, Casper L. and Ruotsalo, Tuukka and Maal{\o}e, Lars and Maistro, Maria},
  booktitle={Proceedings of ACL},
  year={2025},
  note={arXiv:2408.08137}
}

@inproceedings{walker2024mas,
  title={Attribution Quality Metrics with Magnitude Alignment},
  author={Walker, Chase and Simon, Dominic and Chen, Kenny and Ewetz, Rickard},
  booktitle={Proceedings of IJCAI},
  year={2024}
}

@inproceedings{madsen2022recursive,
  title={Evaluating the Faithfulness of Importance Measures in {NLP} by Recursively Masking Allegedly Important Tokens and Retraining},
  author={Madsen, Andreas and Meade, Nicholas and Adlakha, Vaibhav and Reddy, Siva},
  booktitle={Findings of EMNLP},
  year={2022},
  note={arXiv:2110.08412}
}

@inproceedings{hase2021ood,
  title={The Out-of-Distribution Problem in Explainability and Search Methods for Feature Importance Explanations},
  author={Hase, Peter and Xie, Harry and Bansal, Mohit},
  booktitle={Advances in Neural Information Processing Systems (NeurIPS)},
  year={2021},
  note={arXiv:2106.00786}
}

@inproceedings{brandl2024selfexplanations,
  title={A Systematic Comparison between Extractive Self-Explanations and Human Rationales in Text Classification},
  author={Brandl, Stephanie and Eberle, Oliver},
  booktitle={Proceedings of the 6th Workshop on Trustworthy NLP (TrustNLP 2026)},
  pages={563--583},
  month={July},
  year={2026},
  address={San Diego, California},
  publisher={Association for Computational Linguistics},
  doi={10.18653/v1/2026.trustnlp-main.44}
}

@article{banerjee2026lost,
  title={Lost in Interpretation: The Plausibility-Faithfulness Trade-off in Cross-Lingual Explanations},
  author={Banerjee, Somnath and Jha, Pranav and Hazra, Rima and Mukherjee, Animesh},
  journal={arXiv preprint arXiv:2605.19274},
  year={2026}
}

@inproceedings{fong2017meaningful,
  title={Interpretable Explanations of Black Boxes by Meaningful Perturbation},
  author={Fong, Ruth C. and Vedaldi, Andrea},
  booktitle={Proceedings of ICCV},
  year={2017},
  note={arXiv:1704.03296}
}

@inproceedings{fong2019extremal,
  title={Understanding Deep Networks via Extremal Perturbations and Smooth Masks},
  author={Fong, Ruth and Patrick, Mandela and Vedaldi, Andrea},
  booktitle={Proceedings of ICCV},
  year={2019},
  note={arXiv:1910.08485}
}

@article{covert2021explaining,
  title={Explaining by Removing: A Unified Framework for Model Explanation},
  author={Covert, Ian and Lundberg, Scott and Lee, Su-In},
  journal={Journal of Machine Learning Research},
  volume={22}, year={2021},
  note={arXiv:2011.14878}
}

@article{gu2026trace,
  title={A Good Initialization Is All You Need for Faithful Visual Attribution},
  author={Gu, Zihan and Wang, Jiayu and Zhang, Hua and Hu, Yue},
  journal={arXiv preprint arXiv:2607.06726},
  year={2026}
}

@inproceedings{kool2019gumbeltopk,
  title={Stochastic Beams and Where to Find Them: The {Gumbel}-Top-k Trick for Sampling Sequences Without Replacement},
  author={Kool, Wouter and van Hoof, Herke and Welling, Max},
  booktitle={Proceedings of ICML},
  year={2019},
  note={arXiv:1903.06059}
}

@article{rubinstein1999cem,
  title={The Cross-Entropy Method for Combinatorial and Continuous Optimization},
  author={Rubinstein, Reuven Y.},
  journal={Methodology and Computing in Applied Probability},
  volume={1}, pages={127--190}, year={1999}
}

@article{deboer2005cem,
  title={A Tutorial on the Cross-Entropy Method},
  author={de Boer, Pieter-Tjerk and Kroese, Dirk P. and Mannor, Shie and Rubinstein, Reuven Y.},
  journal={Annals of Operations Research},
  volume={134}, pages={19--67}, year={2005}
}

@inproceedings{lei2016rationalizing,
  title={Rationalizing Neural Predictions},
  author={Lei, Tao and Barzilay, Regina and Jaakkola, Tommi},
  booktitle={Proceedings of EMNLP},
  year={2016},
  note={arXiv:1606.04155}
}

@inproceedings{bastings2019interpretable,
  title={Interpretable Neural Predictions with Differentiable Binary Variables},
  author={Bastings, Jasmijn and Aziz, Wilker and Titov, Ivan},
  booktitle={Proceedings of ACL},
  year={2019},
  note={arXiv:1905.08160}
}

@inproceedings{chen2020hedge,
  title={Generating Hierarchical Explanations on Text Classification via Feature Interaction Detection},
  author={Chen, Hanjie and Zheng, Guangtao and Ji, Yangfeng},
  booktitle={Proceedings of ACL},
  year={2020},
  note={arXiv:2004.02015}
}

@inproceedings{jin2020hierarchical,
  title={Towards Hierarchical Importance Attribution: Explaining Compositional Semantics for Neural Sequence Models},
  author={Jin, Xisen and Wei, Zhongyu and Du, Junyi and Xue, Xiangyang and Ren, Xiang},
  booktitle={International Conference on Learning Representations (ICLR)},
  year={2020},
  note={arXiv:1911.06194}
}

@inproceedings{tsang2020archipelago,
  title={How Does This Interaction Affect Me? Interpretable Attribution for Feature Interactions},
  author={Tsang, Michael and Rambhatla, Sirisha and Liu, Yan},
  booktitle={Advances in Neural Information Processing Systems (NeurIPS)},
  year={2020},
  note={arXiv:2006.10965}
}

@String(CVPR  = {\textit{CVPR}})

@String(ICCV  = {\textit{ICCV}})

@String(NIPS  = {\textit{NeurIPS}})

@String(BMVC  =	{BMVC})

@String(ICML  = {\textit{ICML}})

@String(ICLR  = {\textit{ICLR}})

@String(IJCAI = {\textit{IJCAI}})

@String(ACL = {\textit{ACL}})

@String(NAACL = {\textit{NAACL}})

@String(EMNLP = {\textit{EMNLP}})

@String(CSUR = {ACM Comput. Surv.})

@article{shapley1953value,
  title={A value for n-person games},
  author={Shapley, Lloyd S},
  journal={Contributions to the Theory of Games},
  volume={2},
  year={1953}
}

@inproceedings{sundararajan2017axiomatic,
  title={Axiomatic attribution for deep networks},
  author={Sundararajan, Mukund and Taly, Ankur and Yan, Qiqi},
  booktitle=ICML,
  pages={3319--3328},
  year={2017}
}

@inproceedings{scott2017unified,
  title={A unified approach to interpreting model predictions},
  author={Lundberg, Scott M. and Lee, Su-In},
  booktitle=NIPS,
  pages={4765--4774},
  year={2017}
}

@inproceedings{petsiuk2018rise,
  title={{RISE}: Randomized Input Sampling for Explanation of Black-box Models},
  author={Petsiuk, Vitali and Das, Abir and Saenko, Kate},
  booktitle=BMVC,
  pages={151},
  year={2018}
}

@inproceedings{chen2024less,
  title={Less is More: Fewer Interpretable Region via Submodular Subset Selection},
  author={Chen, Ruoyu and Zhang, Hua and Liang, Siyuan and Li, Jingzhi and Cao, Xiaochun},
  booktitle=ICLR,
  year={2024}
}

@inproceedings{zhao2024gradient,
  title={Gradient-based Visual Explanation for Transformer-based {CLIP}},
  author={Zhao, Chenyang and Wang, Kun and Zeng, Xingyu and Zhao, Rui and Chan, Antoni B},
  booktitle=ICML,
  pages={61072--61091},
  year={2024}
}

@inproceedings{chen2025vps,
  title = {Interpreting {{Object-level Foundation Models}} via {{Visual Precision Search}}},
  author = {Chen, Ruoyu and Liang, Siyuan and Li, Jingzhi and Liu, Shiming and Li, Maosen and Huang, Zhen and Zhang, Hua and Cao, Xiaochun},
  booktitle = CVPR,
  year = {2025},
}

@article{gu2025phasewin,
  title={{PhaseWin} Search Framework Enable Efficient Object-Level Interpretation},
  author={Gu, Zihan and Chen, Ruoyu and Zhang, Junchi and Hu, Yue and Zhang, Hua and Cao, Xiaochun},
  journal={arXiv preprint arXiv:2511.10914},
  year={2025}
}

@inproceedings{xiao2025tokenshapley,
  title={{TokenShapley}: Token Level Context Attribution with {Shapley} Value},
  author={Xiao, Yingtai and Zhu, Yuqing and Samyoun, Sirat and Zhang, Wanrong and Wang, Jiachen T and Du, Jian},
  booktitle={Findings of the Association for Computational Linguistics: ACL 2025},
  pages={3882--3894},
  year={2025}
}

@article{zhao2024reagent,
  title={{ReAGent}: A model-agnostic feature attribution method for generative language models},
  author={Zhao, Zhixue and Shan, Boxuan},
  journal={arXiv preprint arXiv:2402.00794},
  year={2024}
}

@inproceedings{zhao2023incorporating,
  title={Incorporating Attribution Importance for Improving Faithfulness Metrics},
  author={Zhao, Zhixue and Aletras, Nikolaos},
  booktitle=ACL,
  pages={4732--4745},
  year={2023}
}

@inproceedings{deyoung2020eraser,
  title={{ERASER}: A benchmark to evaluate rationalized {NLP} models},
  author={DeYoung, Jay and Jain, Sarthak and Rajani, Nazneen Fatema and Lehman, Eric and Xiong, Caiming and Socher, Richard and Wallace, Byron C},
  booktitle=ACL,
  pages={4443--4458},
  year={2020}
}

@inproceedings{hong2025depass,
  title={{DePass}: Unified Feature Attributing by Simple Decomposed Forward Pass},
  author={Hong, Xiangyu and Jiang, Che and Tian, Kai and Qi, Biqing and Sun, Youbang and Ding, Ning and Zhou, Bowen},
  booktitle=NIPS,
  year = {2025}
}

@inproceedings{barkan2021grad,
  title={{Grad-SAM}: Explaining transformers via gradient self-attention maps},
  author={Barkan, Oren and Hauon, Edan and Caciularu, Avi and Katz, Ori and Malkiel, Itzik and Armstrong, Omri and Koenigstein, Noam},
  booktitle={Proceedings of the 30th ACM International Conference on Information \& Knowledge Management},
  pages={2882--2887},
  year={2021}
}

@inproceedings{ancona2018towards,
  title={Towards better understanding of gradient-based attribution methods for Deep Neural Networks},
  author={Ancona, Marco and Ceolini, Enea and {\"O}ztireli, Cengiz and Gross, Markus},
  booktitle={ICLR},
  year={2018}
}

@inproceedings{jacovi2020towards,
  title={Towards Faithfully Interpretable {NLP} Systems: How Should We Define and Evaluate Faithfulness?},
  author={Jacovi, Alon and Goldberg, Yoav},
  booktitle=ACL,
  pages={4198--4205},
  year={2020}
}

@inproceedings{chan2022comparative,
  title={A comparative study of faithfulness metrics for model interpretability methods},
  author={Chan, Chun Sik and Kong, Huanqi and Guanqing, Liang},
  booktitle=ACL,
  pages={5029--5038},
  year={2022}
}

@inproceedings{ju2022logic,
  title={Logic traps in evaluating attribution scores},
  author={Ju, Yiming and Zhang, Yuanzhe and Yang, Zhao and Jiang, Zhongtao and Liu, Kang and Zhao, Jun},
  booktitle=ACL,
  pages={5911--5922},
  year={2022}
}

@inproceedings{nguyen2018comparing,
  title={Comparing automatic and human evaluation of local explanations for text classification},
  author={Nguyen, Dong},
  booktitle=NAACL,
  pages={1069--1078},
  year={2018}
}

@inproceedings{abnar2020quantifying,
  title={Quantifying Attention Flow in Transformers},
  author={Abnar, Samira and Zuidema, Willem},
  booktitle=ACL,
  year={2020}
}

@article{yang2025qwen3,
  title={Qwen3 technical report},
  author={Yang, An and Li, Anfeng and Yang, Baosong and Zhang, Beichen and Hui, Binyuan and Zheng, Bo and Yu, Bowen and Gao, Chang and Huang, Chengen and Lv, Chenxu and others},
  journal={arXiv preprint arXiv:2505.09388},
  year={2025}
}

@inproceedings{atanasova2020diagnostic,
  title={A Diagnostic Study of Explainability Techniques for Text Classification},
  author={Atanasova, Pepa and Simonsen, Jakob Grue and Lioma, Christina and Augenstein, Isabelle},
  booktitle=EMNLP,
  pages={3256--3274},
  year={2020}
}

@inproceedings{kamahi2024counterfactuals,
  title={Counterfactuals As a Means for Evaluating Faithfulness of Attribution Methods in Autoregressive Language Models},
  author={Kamahi, Sepehr and Yaghoobzadeh, Yadollah},
  booktitle={Proceedings of the 7th BlackboxNLP Workshop: Analyzing and Interpreting Neural Networks for NLP},
  pages={452--468},
  year={2024}
}

@article{lyu2024towards,
  title={Towards Faithful Model Explanation in {NLP}: A Survey},
  author={Lyu, Qing and Apidianaki, Marianna and Callison-Burch, Chris},
  journal={Computational Linguistics},
  volume={50},
  number={2},
  pages={657--723},
  year={2024}
}

@article{madsen2022posthoc,
  title={Post-hoc Interpretability for Neural {NLP}: A Survey},
  author={Madsen, Andreas and Reddy, Siva and Chandar, Sarath},
  journal=CSUR,
  volume={55},
  number={8},
  pages={1--42},
  year={2022}
}

@inproceedings{hooker2019benchmark,
  title={A Benchmark for Interpretability Methods in Deep Neural Networks},
  author={Hooker, Sara and Erhan, Dumitru and Kindermans, Pieter-Jan and Kim, Been},
  booktitle=NIPS,
  pages={9737--9748},
  year={2019}
}

@inproceedings{jain2019attention,
  title={Attention is not Explanation},
  author={Jain, Sarthak and Wallace, Byron C},
  booktitle=NAACL,
  pages={3543--3556},
  year={2019}
}

@inproceedings{wiegreffe2019attention,
  title={Attention is not not Explanation},
  author={Wiegreffe, Sarah and Pinter, Yuval},
  booktitle=EMNLP,
  pages={11--20},
  year={2019}
}

@inproceedings{bastings2020elephant,
  title={The Elephant in the Interpretability Room: Why Use Attention as Explanation When We Have Saliency Methods?},
  author={Bastings, Jasmijn and Filippova, Katja},
  booktitle={Proceedings of the Third BlackboxNLP Workshop on Analyzing and Interpreting Neural Networks for NLP},
  pages={149--155},
  year={2020}
}

@inproceedings{ferrando2024information,
  title={Information Flow Routes: Automatically Interpreting Language Models at Scale},
  author={Ferrando, Javier and Voita, Elena},
  booktitle=EMNLP,
  year={2024}
}

@article{lanham2023measuring,
  title={Measuring Faithfulness in Chain-of-Thought Reasoning},
  author={Lanham, Tamera and Chen, Anna and Radhakrishnan, Ansh and Steiner, Benoit and Denison, Carson and Hernandez, Danny and Li, Dustin and Durmus, Esin and Hubinger, Evan and Kernion, Jackson and others},
  journal={arXiv preprint arXiv:2307.13702},
  year={2023}
}

@inproceedings{ferrando2022measuring,
  title={Measuring the Mixing of Contextual Information in the Transformer},
  author={Ferrando, Javier and G{\'a}llego, Gerard I and Costa-juss{\`a}, Marta R},
  booktitle=EMNLP,
  pages={8698--8714},
  year={2022}
}

@inproceedings{kobayashi2020attention,
  title={Attention is Not Only a Weight: Analyzing Transformers with Vector Norms},
  author={Kobayashi, Goro and Kuribayashi, Tatsuki and Yokoi, Sho and Inui, Kentaro},
  booktitle=EMNLP,
  pages={7057--7075},
  year={2020}
}

@article{robertson2009bm25,
  title={The probabilistic relevance framework: {BM25} and beyond},
  author={Robertson, Stephen and Zaragoza, Hugo},
  journal={Foundations and Trends in Information Retrieval},
  volume={3},
  number={4},
  pages={333--389},
  year={2009}
}

@inproceedings{yang2018hotpotqa,
  title={{HotpotQA}: A dataset for diverse, explainable multi-hop question answering},
  author={Yang, Zhilin and Qi, Peng and Zhang, Saizheng and Bengio, Yoshua and Cohen, William W. and Salakhutdinov, Ruslan and Manning, Christopher D.},
  booktitle={Proceedings of the 2018 Conference on Empirical Methods in Natural Language Processing},
  pages={2369--2380},
  year={2018}
}

@inproceedings{ho2020twowiki,
  title={Constructing a multi-hop {QA} dataset for comprehensive evaluation of reasoning steps},
  author={Ho, Xanh and Duong Nguyen, Anh-Khoa and Sugawara, Saku and Aizawa, Akiko},
  booktitle={Proceedings of the 28th International Conference on Computational Linguistics},
  pages={6609--6625},
  year={2020}
}

@inproceedings{hendrycks2021math,
  title={Measuring mathematical problem solving with the {MATH} dataset},
  author={Hendrycks, Dan and Burns, Collin and Kadavath, Saurav and Arora, Akul and Basart, Steven and Tang, Eric and Song, Dawn and Steinhardt, Jacob},
  booktitle={Advances in Neural Information Processing Systems Datasets and Benchmarks Track},
  year={2021}
}

@inproceedings{hendrycks2021mmlu,
  title={Measuring massive multitask language understanding},
  author={Hendrycks, Dan and Burns, Collin and Basart, Steven and Zou, Andy and Mazeika, Mantas and Song, Dawn and Steinhardt, Jacob},
  booktitle={International Conference on Learning Representations},
  year={2021}
}


\FloatBarrier
\appendix
\renewcommand{\topfraction}{0.9}
\renewcommand{\bottomfraction}{0.9}
\renewcommand{\textfraction}{0.07}
\renewcommand{\floatpagefraction}{0.75}
\setcounter{topnumber}{3}
\setcounter{bottomnumber}{2}
\setcounter{totalnumber}{4}
\crefalias{section}{appendix}
\crefalias{subsection}{subappendix}
\crefalias{subsubsection}{subsubappendix}
\makeatletter
\begingroup
\let\TEMPO@origlabel\label
\def\label#1{\TEMPO@origlabel{#1}%
  \def\TEMPO@curlabel{#1}\def\TEMPO@aliasfor{app:method-details}%
  \ifx\TEMPO@curlabel\TEMPO@aliasfor\TEMPO@origlabel{app:priors}\fi}
\section{Method Details and the Role of Linguistic Priors}\label{app:method-details}

This appendix specifies the search and decoding procedures of \cref{sec:method} together with their implementation conventions.
It covers the two anchor-preserving decoders, the probability ordering used by the search-only ablation and the text-enhanced ordering used by \textsc{TEMPO}, and the BM25 query-matching control, which reuses the same search output and releases the anchor constraint.
It closes with a discussion of when a model whose dependencies agree closely with human linguistic structure could make explicit linguistic decoding redundant, separating properties of the algorithms from a hypothesis about model alignment.

\subsection{Scoring contract and intervention domain}\label{app:method-contract}

An attribution instance fixes $(f,x,y,T,U)$ before search.
The source units are nonempty, disjoint sets of token positions with positive integer costs $c_i=|u_i|$, ordered by their first position, and every source position precedes every target position.
When the boundary between $x$ and $y$ is moved to select an earlier generated source span, the original token sequence, chat delimiters, position identifiers and causal attention convention are preserved; the text is never re-rendered through a different chat template.
Protected text remains in the model context and outside $U$.

The scorer replaces exactly the tokens belonging to the selected units, retains their attention visibility, and evaluates the same recorded target under \cref{eq:score}.
Padding replacement is an intervention on token identities; the batch padding and attention mask are unchanged.
Log-probabilities are read at the prediction position preceding each target token, with the shift applied once, and the target denominator $|T|$ is fixed across candidates.
Replacing the mean by the sum within one search multiplies every $F(A)$ by the same positive constant and preserves elite selection in exact arithmetic; reported effects use the mean.
Signed effects, including negative ones, are retained.

The reference score is computed once per instance.
A cache maps a canonical tuple of selected unit indices to its score and is valid for one fixed model, transcript, target and intervention operator.
Scoring uses evaluation mode and a fixed numerical configuration, so a repeated mask reuses its score.
Non-finite scores are treated as errors.
Batching preserves each example's positions, attention mask and target positions, and replay checks compare batched with individual scores before the two are treated as interchangeable.
The same contract applies at every source--target separation.

\FloatBarrier
\subsection{Budgeted cross-entropy search}\label{app:cem-details}

\subsubsection{Proposal distribution and cost-constrained sampling}

Let $b_0=\lfloor\rho_0 C\rfloor$, with $C=\sum_i c_i$ and $\rho_0=0.2$.
The search samples sets from the maximal feasible family
\begin{equation}
\mathcal{M}_{b_0}=\left\{A\subseteq U:
c(A)\le b_0,\quad c(A)+c_i>b_0\ \text{for every }u_i\notin A\right\}.
\label{eq:app-maximal-family}
\end{equation}
Maximality refers to the budget: no further unit can be added.
Since $F$ is nonmonotone, the best set in this family may differ from the best set among all sets of cost at most $b_0$; the restriction concentrates evaluations at the searched budget.

Each unit has a proposal logit $\theta_i$, initially zero.
For each candidate, independent Gumbel noise is added to $\theta_i/\tau$ and all units are sorted by the perturbed keys.
Before cost packing, the resulting permutation $\omega$ follows the without-replacement ranking law of Gumbel sampling~\citep{kool2019gumbeltopk}:
\begin{equation}
q_\theta(\omega)=\prod_{k=1}^{n}
\frac{\exp(\theta_{\omega_k}/\tau)}
{\sum_{\ell=k}^{n}\exp(\theta_{\omega_\ell}/\tau)}.
\label{eq:app-ranking-law}
\end{equation}
The candidate is obtained by traversing $\omega$ and accepting each unit that fits the remaining budget.
For equal unit costs this is Gumbel-top-$k$ selection with $k=\lfloor b_0/c_i\rfloor$; with unequal costs it is a deterministic packing of a random order.
The resulting law differs from independent Bernoulli sampling and from a uniform draw over feasible sets, and independent candidates can coincide even though each contains no repeated unit.

Packing and evaluation treat a unit that fails to fit differently: packing skips it and continues, whereas the strict prefix of the evaluation stops at it.
For costs $(2,3,1)$ in priority order at budget $3$, packing returns the first and third units, while a strict prefix of the same order contains only the first.
Once the packed set is placed before all remaining units, its maximality guarantees that the strict prefix recovers it (\cref{prop:prefix}).
An indivisible atom is never split to fill residual budget.

\subsubsection{Elite fitting and the meaning of the update}

In each round, let $K=\lceil\eta M\rceil$ and retain the $K$ highest-scoring sampled candidates with multiplicity; for $M=32$ and $\eta=0.2$, $K=7$.
Elite ties are resolved by sampling order, and ties for the best candidate keep the earliest observed winner.
The inclusion frequency $e_i$ counts how often unit $i$ occurs among the $K$ samples, so deduplicating expensive evaluations leaves the elite multiset intact.

The frequency update has the standard interpretation of fitting a product-Bernoulli surrogate to the elite masks in CEM~\citep{rubinstein1999cem,deboer2005cem}.
With $a_{j,i}=\ind{u_i\in A_j}$, the unregularized coordinate fit is
\begin{equation}
\widehat q_i\in\argmax_{q\in[0,1]}
\sum_{j\in\mathcal E}
\left[a_{j,i}\log q+(1-a_{j,i})\log(1-q)\right],
\qquad \widehat q_i=e_i.
\label{eq:app-bernoulli-fit}
\end{equation}
Mixing the mean elite log-likelihood with a Bernoulli reference of mean $\rho_0$, with weights $1-\lambda$ and $\lambda$, gives the unconstrained maximizer $(1-\lambda)e_i+\lambda\rho_0$.
\Cref{eq:cem} clips this value away from $0$ and $1$, moves the old logit toward its logit with step $\gamma$, and clips the result to $[-L,L]$.
Probability shrinkage, logit damping and logit clipping are applied in that order; damping in logit space differs from averaging probabilities.

This derivation gives the update its surrogate interpretation.
An exact maximum-likelihood fit of the packed-set distribution induced by \cref{eq:app-ranking-law} would be a different object, since the cost constraint couples unit inclusion and packing maps permutations to sets many-to-one.
Accordingly, $p_i=\sigma(\theta_i^{(R)})$ is a proposal weight: at initialization all $p_i$ equal $1/2$ although equal-cost candidates select about $20\%$ of the units, and neither $\sum_i p_i$ nor $\sum_i c_i p_i$ is constrained to equal $b_0$.
Adding a common constant to every logit leaves the sampling-order distribution unchanged before clipping while changing every sigmoid weight, so absolute sigmoid values are interpretable only under the declared update convention.

Shrinkage is toward the nominal fraction $\rho_0$.
Shrinking toward the realized ratio $b_0/C$ is a nearby convention that differs by less than $1/C$ when rounding is active.
The reported experiments use this realized-ratio convention, as specified in \cref{app:repro-tempo}; the two conventions must not be silently interchanged.
Likewise, $p$ is read from the final update and is never averaged across rounds.

\begin{algorithm}[t]
\small
\caption{Budgeted CEM search for a fixed attribution instance}\label{alg:app-cem}
\KwIn{$U$, costs $c_i$, budget $b_0$, fixed score $F$, $R,M,\eta,\tau,\lambda,\gamma,\epsilon,L$}
\KwOut{Best observed set $A_0$ and final proposal weights $p$}
Initialize $\theta\gets 0$, an instance-local score cache, and no incumbent\;
\For{$r=0,\ldots,R-1$}{
  \For{$j=1,\ldots,M$}{
    Draw independent $g_{j,i}\sim\mathrm{Gumbel}(0,1)$ and sort $\theta_i/\tau+g_{j,i}$ decreasingly\;
    Set $A_{r,j}\gets\varnothing$; traverse this order, adding each unit whose cost still fits $b_0$\;
  }
  Batch-score all previously unseen masks; retrieve cached scores for repeats\;
  Update $A_0$ if a candidate strictly improves the incumbent score\;
  Select the top $K=\lceil\eta M\rceil$ sample indices, retaining repeated masks\;
  Compute $e_i=K^{-1}\sum_{j\in\mathcal E_r}\ind{u_i\in A_{r,j}}$\;
  Apply probability shrinkage, clipping, damped logit update and logit clipping as in \cref{eq:cem}\;
}
Return $A_0$ and $p_i=\sigma(\theta_i)$\;
\end{algorithm}

\subsubsection{Parameters, edge cases and cost}

The settings are $R=5$, $M=32$, $\eta=0.2$, $\tau=1$, $\lambda=0.05$, $\gamma=0.7$, $\epsilon=10^{-4}$ and $L=8$.
The temperature sets the relative strength of proposal logits and sampling noise and is unrelated to generation temperature.
Shrinkage and finite logits maintain exploration; discovery of a global optimum within five rounds is not guaranteed.
The best observed score is nondecreasing as candidates accumulate, whereas the quality of a new round's samples need not improve monotonically, which is why both $A_0$ and $p$ are retained: the best candidate may have appeared before the last round.

If $U$ is empty, the attribution is the empty permutation.
If no unit fits $b_0$, all candidates are empty, $F(\varnothing)=0$, the order is uninformative at the searched budget, and ties are resolved deterministically; atoms are still never split and the budget is unchanged.
For nondegenerate instances, at most $RM$ distinct candidate evaluations and one reference are needed, often fewer because of caching.
With batch size $m\le M$ there are at most $R\lceil M/m\rceil$ candidate-scoring batches, and the rounds remain sequential because each proposal depends on the current elite set.
Unit sorting costs $O(RMn\log n)$ in a direct implementation, in addition to model scoring, whose per-batch cost grows with sequence length.
A fixed query count therefore bounds the number of scoring calls, while computation, memory and ranking quality still depend on the size of the attribution problem.

\FloatBarrier
\subsection{Two anchor-preserving decoders}\label{app:decoder-details}

Both decoders consume the same $(U,c,A_0,p)$, use the same tie-breaking order, return a permutation of exactly $U$, and issue no further search, model queries or use of reference-evidence labels.
Let $Q_{\mathrm{in}}=A_0$ and $Q_{\mathrm{out}}=U\setminus A_0$.
Each decoder orders the two blocks separately and places the inside block before the outside block, so both satisfy $P_\pi(b_0)=A_0$ by \cref{prop:prefix}, including when atoms leave budget unspent.
Their agreement on Drop@20\% and Recall@20\% is therefore structural and says nothing about the remainder of the ranking.

\subsubsection{Probability ordering: the search-only decoder}\label{app:probability-decoder}

Within each block, units are sorted by decreasing $p_i$ with ties broken by original token position:
\begin{equation}
\pi_{\mathrm{prob}}=
\operatorname{sort}_{(-p_i,\,\mathrm{pos}(u_i))}(A_0)
\mathbin{\Vert}
\operatorname{sort}_{(-p_i,\,\mathrm{pos}(u_i))}(U\setminus A_0),
\label{eq:app-probability-order}
\end{equation}
where $\Vert$ denotes concatenation.
This is the search-only ordering of \cref{app:ablation}: it removes the linguistic decoder while preserving the searched intervention.
A global sort of all units by $p_i$ would be a different method, since it could change the $b_0$ set.
Sorting logits in place of sigmoid weights gives the same order in exact arithmetic, provided clipping and ties are handled consistently.

The decoder assumes finite proposal weights aligned one-to-one with the units, a maximal feasible anchor and stable ties.
Its modeling assumption is that, within each block, higher proposal weight is useful evidence about which units to place earlier at budgets other than $b_0$.
CEM optimizes sets at one budget and leaves this assumption open: co-selected units can obtain similar weights even when their individual effects differ, and interchangeable units can divide their elite frequency.
The decoder is thus a deterministic extension of the search whose prefixes beyond $b_0$ carry no optimality guarantee.

\subsubsection{Text-enhanced ordering: bundles, split and saturation}\label{app:text-decoder}

The text-enhanced decoder adds a local structural prior to this extension.
It assumes that units of a short linguistic expression often carry related evidence, so keeping them adjacent in the ranking is useful when finite search has separated their proposal weights.
The assumption concerns ordering between budgets only; CEM masks remain free to delete parts of words or clauses.

Segmentation is computed from the original public source text and token-to-character offsets, before any padding replacement, with character and byte positions converted rather than interchanged.
Lexical grouping recognizes words, numerals and punctuation, and clause boundaries are surface cues from punctuation and line breaks.
A token or indivisible unit that crosses lexical groups joins those groups for grouping purposes, so each unit is assigned once; distinct token positions with overlapping Unicode offsets remain distinct tokens for costing.
An atom takes precedence over a textual boundary and is assigned to a clause by a fixed convention, its first character.
For disjoint source regions, grouping is performed within each region, so selecting distant spans never merges them into one expression.
In source order, whole lexical groups within a clause are merged until the next group would exceed eight tokens; a new bundle starts there or at a clause boundary, and a word or atom longer than eight tokens stays whole.
Eight thus acts as an assembly threshold, and the bundles partition the intervention units.
The segmentation convention is part of the decoder specification, since a punctuation heuristic is not equally suited to every language, domain or source layout.

Every bundle $B$ is then split into $B\cap A_0$ and $B\setminus A_0$, discarding empty parts; the split may separate a word's units between the anchor blocks but never splits a unit.
Within a block $Q$, the probability order is computed first and the rank of each unit with $p_i>0.9$ is reserved; these are ranks among units, independent of token cost.
Each part's cost-weighted density $d(B')$ is computed from \cref{eq:density}, including its reserved units.
Parts are sorted by decreasing density with ties broken by earliest original position, units within a part by decreasing $p_i$ with the same positional tie rule; reserved units are removed from the concatenated list and the remaining units fill the unreserved ranks in order.
This is done separately for $Q_{\mathrm{in}}$ and $Q_{\mathrm{out}}$.

\begin{algorithm}[t]
\small
\caption{Text-enhanced decoding of fixed search artifacts}\label{alg:app-decoder}
\KwIn{Units $U$, costs $c_i$, anchor $A_0$, weights $p_i$, source offsets and text}
\KwOut{A permutation $\pi_{\mathrm{text}}$ preserving the anchor prefix}
Build a disjoint bundle partition using word groups, clause boundaries and the eight-token threshold\;
\ForEach{$Q$ in $(A_0,U\setminus A_0)$}{
  Compute the probability order $v$ of $Q$\;
  Reserve in $v$ each rank occupied by a unit with $p_i>0.9$\;
  Form all nonempty bundle parts $B'=B\cap Q$\;
  Compute $d(B')$ from all its units, including reserved ones\;
  Sort parts by decreasing $d(B')$ and units within parts by decreasing $p_i$, with positional ties\;
  Concatenate the sorted parts and remove reserved units to obtain a list $w$\;
  Fill the unreserved ranks of $v$ from $w$ in order, retaining every reserved rank\;
}
Concatenate the inside-block and outside-block orders to obtain $\pi_{\mathrm{text}}$\;
\end{algorithm}

The saturation rule preserves a strong proposal preference under the declared update convention; the threshold $p_i>0.9$ is a design constant with no calibration interpretation.
Reserved units can interrupt the adjacency of a bundle's remaining units, and the anchor split separates its inside and outside parts, so the text prior encourages grouping subject to these constraints.
Cost normalization makes density comparable across parts of different size; it involves no knapsack solution and no additive model of $F$.

The authoritative output is the permutation together with the units and their costs.
An interface requiring scalar scores can assign unit $\pi_r$ the ordinal value $(n-r+1)/n$ and copy it to the unit's tokens; these values encode rank, and re-sorting raw proposal weights after decoding would discard the text-enhanced order.
Both decoders take $O(n\log n)$ sorting time in a direct implementation, plus a linear text-segmentation pass for the text-enhanced one, and neither requires another target evaluation.

\FloatBarrier
\subsection{BM25 query matching with the anchor released}\label{app:bm25-details}

The query-matching control of \cref{sec:control,app:priors} adds a different prior, lexical relevance to the public question.
It uses the question as query and the source sentences containing eligible units as documents; sentence statistics are computed on the original public text, and only eligible units can enter the final intervention.
The query excludes the generated target, reference answers and evidence annotations.
Extraction prefers an explicitly marked question/problem field and otherwise a question-mark-terminated line; absent a valid public query, the query is empty.
Case-folded lexical terms containing letters or digits are retained, and the fixed stop-word list is
\begin{quote}
\small\ttfamily\raggedright
a an the is are was were be been being and or of to in on at for from by with as it its this that these those what which who where when how do does did has have had can could would should please answer question passage problem typical special.
\end{quote}
Numerals and within-word punctuation follow the lexical convention of the text processor, and query terms are deduplicated.

For $N$ candidate sentences, let $f_{t,s}$ be the frequency of term $t$ in sentence $s$, $\mathrm{df}_t$ its document frequency, $\ell_s$ the number of retained lexical terms in $s$, and $\bar\ell=\max(1,N^{-1}\sum_s\ell_s)$ for $N>0$.
The implementation uses the positive-IDF BM25 form~\citep{robertson2009bm25}
\begin{equation}
v_s=\sum_{t\in\mathcal Q}
\log\!\left(1+\frac{N-\mathrm{df}_t+0.5}{\mathrm{df}_t+0.5}\right)
\frac{f_{t,s}(k_1+1)}
{f_{t,s}+k_1(1-b+b\ell_s/\bar\ell)},
\quad k_1=1.2,\quad b=0.75.
\label{eq:app-bm25-score}
\end{equation}
An empty intervention domain returns the empty order.
Otherwise, with $v_{\max}=\max_s v_s$, a unit assigned to sentence $s$ receives $h_i=v_s/v_{\max}$ if $v_{\max}>0$ and $h_i=0$ if every sentence score is zero; an atom crossing a sentence boundary is assigned by its first source character.
The adjusted weight is exactly \cref{eq:bm25}, $p'_i=p_i+0.3\max(\max_j p_j-\min_j p_j,0.05)h_i$, an ordering score that may leave $[0,1]$ and is left unclipped.

The control sorts all units globally by decreasing $p'_i$ with positional ties, without the bundle/saturation decoder and without placing $A_0$ first.
It can therefore admit units outside $A_0$ before units inside it and change $P_\pi(b_0)$; even when $h_i=0$ everywhere, the fallback is global probability ordering, which likewise releases the anchor.

The control's hypothesis is that question-matching sentences tend to contain annotated evidence.
This can improve localization while departing from the model's measured dependence, since the question's words need not identify what drove the fixed output.
The comparison in \cref{tab:control} reports this divergence on a shared cohort.
Because the control changes both the ordering signal and the anchor constraint, that comparison leaves the effect of BM25 reweighting alone unresolved; an anchor-preserving BM25 variant would be a separate diagnostic and would retain Recall@20\% by construction when applied to the same search output.

\begin{table}[!ht]
\centering
\caption{Three ways to decode the same search artifacts. All issue zero additional model queries. Only the first two preserve the searched intervention at $b_0$.}
\label{tab:app-decoder-contracts}

\begingroup
\tabsizeSmall
\tabsetup

\begin{tabularx}{\linewidth}{L{58pt} V >{\raggedright\arraybackslash}X >{\raggedright\arraybackslash}X}
\toprule[\tabruleheavy]
Ordering & \cellcolor{attrHead}Additional information & \cellcolor{attrHead}Anchor and intended role \\
\midrule[\tabrulelight]
Search only & Proposal weights and source positions & Preserved; extend the mask search to a complete order. \\
Text enhanced & Word/clause structure and offsets & Preserved; regularize the order within each anchor block. \\
BM25 control & Public question and sentence term statistics & Released; favor lexical relevance and probe localization versus faithfulness. \\
\bottomrule[\tabruleheavy]
\end{tabularx}
\endgroup
\end{table}

\FloatBarrier
\subsection{When could human alignment make linguistic decoding redundant?}\label{app:alignment-prior}

\subsubsection{The hypothesis and the relevant notion of alignment}

A plausible hypothesis is that a model strongly aligned with human linguistic and task semantics already exposes coherent source dependencies through its response to intervention.
Perturbing pieces of the same meaningful expression would then affect the selected target in related ways, allowing the elite-mask updates to produce a stable order without an external grouping rule; the model's scoring behavior would supply the structure that the text-enhanced decoder otherwise imposes, and probability ordering could match it while avoiding a surface segmentation prior that may be inappropriate for the domain.

The relevant property is \emph{intervention-level agreement with linguistic structure}, a stronger condition than fluent explanation or instruction following.
Human preference alignment on ordinary text leaves open how a model responds when tokens are replaced by visible padding, and whether a population of $32$ masks over five rounds reveals every useful within-set distinction.
The proposed relationship between alignment and decoder redundancy is therefore an empirical hypothesis about models rather than a consequence of either definition.

The scope of redundancy also matters.
At the searched budget, both anchor-preserving decoders return $A_0$ for every model, so linguistic decoding is already unnecessary there.
The substantive question is whether linguistic structure improves the ordering inside and beyond $A_0$, and hence performance at other budgets.
Here ``mask optimization alone'' means CEM followed by the minimal deterministic ordering of \cref{eq:app-probability-order}, since CEM by itself returns a set and proposal weights.

\subsubsection{A sufficient condition for exact redundancy}

The following condition, a property of the realized proposal weights and bundle partition, guarantees that the linguistic decoder changes nothing.

\begin{proposition}[Separated bundle ranges]\label{prop:app-decoder-equality}
Fix the same $(U,c,A_0,p)$ for both anchor-preserving decoders.
In each anchor block, suppose its nonempty bundle parts can be ordered $B_1,\ldots,B_q$ so that
\begin{equation}
\min_{u_i\in B_j}p_i>\max_{u_i\in B_{j+1}}p_i
\qquad\text{for every }j<q.
\label{eq:app-separated-ranges}
\end{equation}
If both decoders use the same within-part tie rule, then $\pi_{\mathrm{text}}=\pi_{\mathrm{prob}}$, including under the saturation rule.
\end{proposition}
\noindent\emph{Proof.}
Every density is a positive-cost weighted average and lies between the minimum and maximum proposal weights of its part, so \cref{eq:app-separated-ranges} orders the part densities in the same order as all their constituent weights.
Concatenating the parts with decreasing weights within each part is exactly the probability order of the block, and removing the reserved units and reinserting them at their original probability ranks leaves this sequence unchanged.
The argument applies to both anchor blocks, whose concatenation is shared.\hfill\qedsymbol

An illustrative regime is $p_i=\mu_j+\varepsilon_i$ for $u_i\in B_j$, with $|\varepsilon_i|\le\delta$ and $\mu_j-\mu_{j+1}>2\delta$: within-part variation is then too small to mix the parts' ranges, and the proposition applies.
This is a diagnostic model for the realized weights, independent of any statistical assumption of CEM, and shows how coherent, well-separated proposal weights make grouping redundant.
Exact redundancy also occurs when every unit is reserved by saturation.
Conversely, identical rankings can arise from uninformative ties, so decoder agreement by itself is uninformative about alignment or faithfulness.

Removing the anchor partition requires an additional condition.
When both anchor blocks are nonempty, $\min_{i\in A_0}p_i>\max_{i\notin A_0}p_i$ ensures that a global probability sort also places the entire anchor first; without it, dropping the linguistic prior gives no reason to discard the verified set $A_0$.

\subsubsection{Why alignment need not eliminate the prior}

Finite search can leave the internal order underdetermined even for a simple, consistent score.
Take ten unit-cost units, $b_0=2$, and
\begin{equation}
F(A)=\ind{u_1\in A}+9\ind{u_2\in A}.
\label{eq:app-order-counterexample}
\end{equation}
If every round's elite multiset contains only $\{u_1,u_2\}$, the inclusion frequencies and logits of the two units remain equal from the common initialization, and position-based ties place $u_1$ before $u_2$ although their singleton effects are $1$ and $9$.
The search has identified the best two-unit set without identifying the best first unit.
This is a possible finite-search outcome under the stated sampling rule; it shows that even an additive objective need not make proposal weights recover contribution magnitudes.
Textual grouping does not resolve this example either, since its benefit depends on relevant structural information.

More generally, redundant expressions can substitute for one another in elite masks, complementary units can matter only jointly, and a negation or numeral can make one token within an otherwise coherent phrase decisive.
Alignment with human semantics is compatible with all of these effects.
The text decoder may reduce fragmentation when grouping is appropriate or introduce bias when a surface bundle combines units with different roles; the saturation rule limits some rearrangements, and whether the remaining ones improve faithfulness is an empirical matter.
A larger query budget reduces sampling variability, yet a single-budget objective identifies other budgets only under further assumptions.

The hypothesis reads differently for BM25.
Linguistic grouping supplies a prior over \emph{local source structure}, whereas BM25 supplies a prior over \emph{relevance to the question} and releases the anchor.
Alignment that makes the former redundant leaves the latter open, as it leaves open whether reference-evidence localization coincides with deletion faithfulness; conversely, higher recall under BM25 shows only how a question-matching order fares under the annotation metric.

\subsubsection{A falsifiable evaluation of the hypothesis}

The hypothesis should be evaluated on model families or checkpoints whose alignment is measured independently of these attribution outcomes.
Matched checkpoints with the same architecture and tokenizer are preferable, scoring the same fixed transcript, source units and target at each checkpoint; an evaluation on model-generated output changes the target and is reported separately.
Sequence length, source--target separation, replacement protocol and search budget are controlled, and within each checkpoint and seed the same $(A_0,p)$ is decoded both ways, so that a decoder effect is never confounded with a new search.

The primary comparison is the paired difference in deletion AUC and in off-anchor budget effects between $\pi_{\mathrm{text}}$ and $\pi_{\mathrm{prob}}$, with a pre-specified equivalence margin and paired uncertainty estimates over source problems, since an undetected difference is distinct from equivalence.
Seed variation, proposal ties, the fraction of reserved units, within-bundle weight variation and decoder ranking disagreement distinguish coherent weights from degenerate agreement, and varying the search budget as a separate factor separates model alignment from the amount of search evidence.
An aligned model can make the prior redundant by matching or exceeding its faithfulness without satisfying the sufficient condition above, which serves as a transparent diagnostic rather than a necessary criterion.

BM25 requires a further separation of effects: probability and BM25-adjusted weights compared both with and without the anchor constraint, holding the search fixed, which isolates lexical reweighting from anchor release.
This diagnostic is proposed here, with localization and faithfulness evaluated separately on matched cohorts and annotations used only for evaluation.
The decoder and query-matching experiments of \cref{app:ablation,sec:control} measure decoder and query-matching performance; alignment enters only in the evaluation proposed above.
Support for the hypothesis would require strong alignment together with a reproducibly negligible benefit from the linguistic decoder; a persistent positive decoder benefit under the controlled comparison would bound it.
\FloatBarrier

\endgroup
\makeatother
\section{Implementation Details, Datasets and Methods settings}\label{app:implementation}

\subsection{Experimental settings}\label{app:repro-protocol}

All experiments use a single NVIDIA RTX PRO 6000 Blackwell Max-Q GPU, with PyTorch \texttt{2.11.0+cu128} and Transformers \texttt{5.8.1}.
Qwen3-8B and Qwen3.5-9B use their native chat templates with thinking disabled and greedy generation.
Generation and deletion evaluation use BF16; Integrated Gradients uses FP32.
Generation and likelihood scoring use native SDPA where supported, whereas information-flow methods and DePASS use native eager attention.
Qwen3.5's recurrent layers use the PyTorch delta-rule implementation.

The generated token sequence and attribution target are fixed before evaluation and shared across methods and deletion budgets.
\Cref{tab:repro-targets} gives the generation limits and targets; eligibility criteria and metric cohorts are specified in \cref{app:setup}.
The supplied mathematical prefix remains part of the input.

\begin{table}[htbp]
\centering
\caption{Maximum generation lengths and fixed attribution targets.}
\label{tab:repro-targets}

\begingroup
\tabsizeSmall
\tabsetup

\begin{tabularx}{\linewidth}{L{58pt} V R >{\raggedright\arraybackslash}X}
\toprule[\tabruleheavy]
Task & \cellcolor{attrHead}Maximum new tokens & \cellcolor{attrHead}Target \\
\midrule[\tabrulelight]
NIAH & 64 & Generated answer \\
Multi-hop QA & 96 & Generated answer \\
Mathematics & 1024 & Full visible generated continuation \\
MCQ & 32 & Generated option-letter span \\
Code & 2048 & Full generated code target \\
\bottomrule[\tabruleheavy]
\end{tabularx}
\endgroup
\end{table}

All methods are evaluated on the same public candidate region and indivisible units, with padding replacement and strict-prefix deletion as defined in \cref{app:method-contract,app:metrics}.
Scalar token scores are averaged within each unit and ranked decreasingly, retaining their signs and breaking ties by source order.
TEMPO restricts its search to the candidate units; information-flow methods propagate through the full computation and filter their output scores to those units.
Reference-evidence annotations are used only for evaluation.

\subsection{Baseline implementations}\label{app:repro-baselines}

For gradient and leave-one-out methods, $\mathcal L$ denotes the sum of fixed-target log probabilities; reported deletion effects use the per-token mean.

\paragraph{IFR and FlashTrace.}
IFR~\citep{ferrando2024information} uses the tokenwise path of the FlashTrace implementation, averaging importance over target positions.
FlashTrace~\citep{pan2026flashtrace} uses span aggregation with one recursive hop.
Both use the actual generated IDs, native attention, chunk size 64, sink chunk size 8 and renormalization threshold zero.
Their nonnegative scores measure information flow to generated-token representations.

\paragraph{Gradient $\times$ Input and IG.}
Gradient $\times$ Input~\citep{ancona2018towards} returns $\langle E_i,\nabla_{E_i}\mathcal L\rangle$.
IG~\citep{sundararajan2017axiomatic} follows a straight path from padding embeddings at user positions, keeping system/template positions and generated history fixed.
Adaptive Simpson integration uses FP32, an initial setting of 32 nodes, a maximum of 512 nodes, and absolute and relative tolerances of $0.05$.
Budget-limited runs are retained as unconverged, without rescaling scores to enforce completeness.

\paragraph{DePASS.}
We adapt the full-token softmax decomposition~\citep{hong2025depass} to native model operations, using temperature $0.1$ and one component per sequence token plus a remainder.
The readout sums target-token logit contributions at their prediction positions.
For Qwen3.5, the available FlashTrace path fails to reconstruct the full hybrid mixer, and DePASS lacks a hybrid-layer decomposition; these baselines are therefore evaluated only on Qwen3-8B.

\paragraph{AttriBoT.}
We evaluate the lossless prefix-cache leave-one-out component~\citep{liu2025attribot}, adapted to token padding replacement with batch size eight.
Scores are decreases in $\mathcal L$.
The unchanged prefix is reused and the intervened suffix recomputed, including recurrent states on Qwen3.5.
Hierarchical, proxy-model and pruning accelerations are not used.

\paragraph{CAMAB.}
Linear Thompson sampling~\citep{pan2026camab} is adapted to token retention, with unselected user tokens padded.
It uses 40 iterations, an intercept, a full Gaussian posterior, prior mean zero, prior variance one and observation-noise variance $0.01$.
The reward is mean target log probability; scores are posterior-mean token coefficients excluding the intercept.

\subsection{TEMPO configuration}\label{app:repro-tempo}

Search and decoding use the parameters in \cref{app:cem-details,app:text-decoder}.
The executed update substitutes $b_0/C$ for the nominal $\rho_0$ in \cref{eq:cem}; summed target log probabilities are used during search, preserving candidate order for the fixed target.
TEMPO and CAMAB use random seed 20260917.
Search candidates are scored individually, and dense deletion evaluation uses batches of four masks.
The reported decoder applies strict $p_i>0.9$ rank protection.
Search-only and BM25 controls reuse the same search output as specified in \cref{app:probability-decoder,app:bm25-details}.

\FloatBarrier

\section{Supplementary Experiments}\label{app:supp}

\subsection{Per-Task Results on Qwen3-8B}\label{app:pertask}

\begin{figure}[!ht]
\centering
\includegraphics[width=\linewidth]{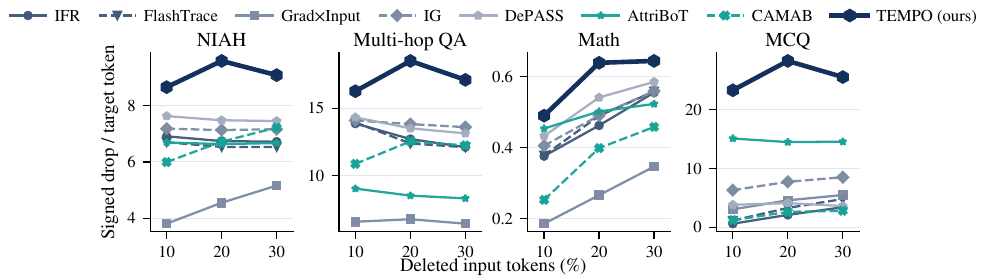}
\caption{Signed drop per target token on Qwen3-8B at the $10\%$, $20\%$ and $30\%$ budgets, each a fraction of the total token cost of the intervention units, averaged over each task's inputs (the per-task values behind \cref{tab:main}; \cref{app:pertask}). $20\%$ is the budget at which \textsc{TEMPO}'s search operates, and \textsc{TEMPO} is above all seven baselines at all three budgets on every task.}
\label{fig:curves}
\end{figure}

This section gives the full version of the comparison that \cref{tab:localization} shows for three methods: per-task values for the four tasks are in \cref{tab:pertask}, the signed drop at the three fixed budgets behind \cref{tab:main} is in \cref{fig:curves}, and both are discussed in \cref{sec:main} and \cref{sec:localization}.
Beyond the per-task AUC and \mbox{D@20} of \cref{tab:main} with the four-task macro, this section adds all eight methods across all four task families, the remaining fixed budgets, the localization columns and the budget sweep of \cref{fig:curves}.

\begin{table}[!ht]
\centering
\caption{Per-task results on Qwen3-8B (full cohort). \Cref{tab:localization} in the main text gives the corresponding localization columns for three of these methods; this table gives all eight. NIAH pools the short- and long-needle variants. Faithfulness $n$: NIAH 179, multi-hop 51, math 79, MCQ 94; localization $n$: NIAH 200, multi-hop 100, math 39, MCQ 94 (433 in total). The time column is measured on the 473 inputs for which every method produced an attribution, not on the faithfulness cohort. Best per column in bold, and a column whose best value is attained by more than one method is left unbolded.}
\label{tab:pertask}

\begingroup
\tabsizeScript
\tabsetup
\setlength{\extrarowheight}{1.0pt}

\begin{tabularx}{\linewidth}{L{34pt} L{54pt} V RRRR V RR V R}
\toprule[\tabruleheavy]
Task & Method & \cellcolor{attrHead}AUC & \cellcolor{attrHead}Drop@10\% & \cellcolor{attrHead}Drop@20\% & \cellcolor{attrHead}Drop@30\% & \cellcolor{attrHead}Recall@20\% & \cellcolor{attrHead}NDCG@10 & \cellcolor{attrHead}Time (s) \\
\midrule[\tabrulelight]
\multirow{8}{*}{NIAH}
 & IFR~\citep{ferrando2024information} & 6.36 & 6.91 & 6.74 & 6.72 & \textbf{0.891} & 0.999 & 2.84 \\
 & FlashTrace~\citep{pan2026flashtrace} & 6.18 & 6.70 & 6.53 & 6.53 & 0.849 & 0.999 & 0.67 \\
 & Grad$\times$Input~\citep{ancona2018towards} & 5.36 & 3.80 & 4.55 & 5.16 & 0.332 & 0.312 & \textbf{0.33} \\
 & IG~\citep{sundararajan2017axiomatic} & 6.98 & 7.18 & 7.13 & 7.16 & 0.763 & 0.971 & 198.7 \\
 & DePASS~\citep{hong2025depass} & 7.06 & 7.63 & 7.48 & 7.45 & 0.614 & 0.961 & 244.4 \\
 & AttriBoT~\citep{liu2025attribot} & 6.65 & 6.69 & 6.63 & 6.67 & 0.543 & 0.998 & 162.2 \\
 & CAMAB~\citep{pan2026camab} & 6.59 & 5.99 & 6.72 & 7.22 & 0.309 & 0.369 & 6.06 \\
\rowcolor{tabfocus} & \textsc{TEMPO} & \textbf{8.00} & \textbf{8.66} & \textbf{9.59} & \textbf{9.09} & 0.273 & 0.469 & 24.4 \\
\midrule[\tabrulelight]
\multirow{8}{*}{Multi-hop}
 & IFR~\citep{ferrando2024information} & 11.79 & 13.86 & 12.71 & 12.10 & \textbf{0.520} & 0.534 & 0.23 \\
 & FlashTrace~\citep{pan2026flashtrace} & 11.91 & 13.95 & 12.38 & 12.10 & 0.488 & 0.533 & 0.18 \\
 & Grad$\times$Input~\citep{ancona2018towards} & 7.07 & 6.56 & 6.74 & 6.41 & 0.331 & 0.400 & \textbf{0.11} \\
 & IG~\citep{sundararajan2017axiomatic} & 12.63 & 14.09 & 13.82 & 13.60 & 0.392 & 0.407 & 38.0 \\
 & DePASS~\citep{hong2025depass} & 12.37 & 14.32 & 13.51 & 13.13 & 0.357 & 0.482 & 9.45 \\
 & AttriBoT~\citep{liu2025attribot} & 9.08 & 9.02 & 8.50 & 8.30 & 0.452 & \textbf{0.593} & 6.10 \\
 & CAMAB~\citep{pan2026camab} & 11.57 & 10.86 & 12.53 & 12.24 & 0.255 & 0.289 & 2.16 \\
\rowcolor{tabfocus} & \textsc{TEMPO} & \textbf{14.04} & \textbf{16.27} & \textbf{18.52} & \textbf{17.11} & 0.249 & 0.342 & 8.68 \\
\midrule[\tabrulelight]
\multirow{8}{*}{Math}
 & IFR~\citep{ferrando2024information} & 0.592 & 0.376 & 0.462 & 0.555 & 0.308 & 0.187 & 9.87 \\
 & FlashTrace~\citep{pan2026flashtrace} & 0.597 & 0.378 & 0.490 & 0.558 & 0.326 & 0.175 & 0.29 \\
 & Grad$\times$Input~\citep{ancona2018towards} & 0.442 & 0.186 & 0.266 & 0.347 & 0.193 & 0.090 & \textbf{0.12} \\
 & IG~\citep{sundararajan2017axiomatic} & 0.592 & 0.405 & 0.491 & 0.559 & 0.362 & 0.224 & 38.5 \\
 & DePASS~\citep{hong2025depass} & 0.605 & 0.433 & 0.541 & 0.585 & 0.368 & 0.182 & 16.6 \\
 & AttriBoT~\citep{liu2025attribot} & 0.571 & 0.454 & 0.502 & 0.523 & \textbf{0.375} & \textbf{0.256} & 5.22 \\
 & CAMAB~\citep{pan2026camab} & 0.538 & 0.253 & 0.399 & 0.458 & 0.197 & 0.129 & 2.47 \\
\rowcolor{tabfocus} & \textsc{TEMPO} & \textbf{0.629} & \textbf{0.490} & \textbf{0.639} & \textbf{0.644} & 0.254 & 0.189 & 9.91 \\
\midrule[\tabrulelight]
\multirow{8}{*}{MCQ}
 & IFR~\citep{ferrando2024information} & 3.58 & 0.61 & 2.10 & 3.40 & 0.006 & 0.000 & 0.15 \\
 & FlashTrace~\citep{pan2026flashtrace} & 3.77 & 1.13 & 3.28 & 4.79 & 0.027 & 0.000 & 0.35 \\
 & Grad$\times$Input~\citep{ancona2018towards} & 4.77 & 3.04 & 4.57 & 5.47 & 0.266 & 0.038 & \textbf{0.10} \\
 & IG~\citep{sundararajan2017axiomatic} & 6.34 & 6.30 & 7.71 & 8.50 & 0.355 & 0.089 & 57.6 \\
 & DePASS~\citep{hong2025depass} & 3.65 & 3.81 & 4.10 & 3.60 & 0.208 & 0.032 & 5.84 \\
 & AttriBoT~\citep{liu2025attribot} & 11.08 & 15.06 & 14.45 & 14.52 & \textbf{0.722} & \textbf{0.672} & 3.85 \\
 & CAMAB~\citep{pan2026camab} & 3.87 & 1.20 & 2.62 & 2.80 & 0.077 & 0.000 & 2.15 \\
\rowcolor{tabfocus} & \textsc{TEMPO} & \textbf{17.33} & \textbf{23.25} & \textbf{28.23} & \textbf{25.49} & 0.656 & 0.656 & 8.56 \\
\bottomrule[\tabruleheavy]
\end{tabularx}
\endgroup
\end{table}

\FloatBarrier
\subsection{NIAH by Needle Length}\label{app:needle}

\Cref{tab:needle} adds the per-variant values and the cohort of each metric behind the short- and long-needle comparison of \cref{sec:needle}.
NIAH pairs every source problem with a short ($11$--$23$-token) and a long ($53$--$65$-token) needle, so reference-evidence size varies while question and context stay fixed.
Recall@20\% and SB$\alpha$-NDCG@10 are computed on the 100 short and 100 long inputs with annotations, while the AUC and Drop@20\% columns use the 95 short and 84 long inputs with a valid fixed target; the table reports all four metrics, with Recall@20\% primary.
Faithfulness barely moves. Every method's AUC rises by $0.1$--$0.34$ from short to long needles, the Recall@20\% ordering is unchanged, and \textsc{TEMPO} leads both variants on AUC and Drop@20\%.
SB$\alpha$-NDCG@10, saturated once the first needle tokens are found, stays at $0.96$--$1.00$ for IFR, FlashTrace, IG, DePASS and AttriBoT, whereas Recall@20\% falls for every method.
A long needle is located as reliably as a short one yet covered less within a $20\%$ budget, because token recall rewards the whole evidence segment while deletion faithfulness rewards the tokens the answer depends on.

\begin{table}[!ht]
\centering
\caption{NIAH by needle length on Qwen3-8B; best per column in bold, and a column whose best value is attained by more than one method is left unbolded.}
\label{tab:needle}

\begingroup
\tabsizeFootnote
\tabsetup

\begin{tabularx}{\linewidth}{L{62pt} V RR V RR V RR V RR}
\toprule[\tabruleheavy]
 & \multicolumn{2}{cV}{\cellcolor{attrHead}\textbf{Recall@20\%$\uparrow$}} & \multicolumn{2}{cV}{\cellcolor{attrHead}\textbf{NDCG@10$\uparrow$}} & \multicolumn{2}{cV}{\cellcolor{attrHead}\textbf{AUC$\uparrow$}} & \multicolumn{2}{c}{\cellcolor{attrHead}\textbf{Drop@20\%$\uparrow$}} \\
Method & short & long & short & long & short & long & short & long \\
\midrule[\tabrulelight]
IFR~\citep{ferrando2024information} & \textbf{0.984} & \textbf{0.798} & \textbf{0.999} & 0.999 & 6.30 & 6.42 & 6.65 & 6.85 \\
FlashTrace~\citep{pan2026flashtrace} & 0.935 & 0.762 & 0.998 & 0.999 & 6.13 & 6.24 & 6.47 & 6.61 \\
Grad$\times$Input~\citep{ancona2018towards} & 0.361 & 0.304 & 0.327 & 0.297 & 5.20 & 5.54 & 4.45 & 4.66 \\
IG~\citep{sundararajan2017axiomatic} & 0.878 & 0.648 & 0.971 & 0.971 & 6.91 & 7.05 & 7.06 & 7.22 \\
DePASS~\citep{hong2025depass} & 0.709 & 0.520 & 0.961 & 0.961 & 6.97 & 7.17 & 7.37 & 7.61 \\
AttriBoT~\citep{liu2025attribot} & 0.657 & 0.430 & 0.998 & 0.999 & 6.50 & 6.81 & 6.55 & 6.73 \\
CAMAB~\citep{pan2026camab} & 0.361 & 0.256 & 0.341 & 0.397 & 6.51 & 6.69 & 6.68 & 6.77 \\
\rowcolor{tabfocus} \textsc{TEMPO} & 0.307 & 0.240 & 0.457 & 0.481 & \textbf{7.88} & \textbf{8.14} & \textbf{9.41} & \textbf{9.80} \\
\bottomrule[\tabruleheavy]
\end{tabularx}
\endgroup
\end{table}

\FloatBarrier
\subsection{Math: Misleading and Correct Prefixes}\label{app:math}

This section adds the split of the math family by outcome and the per-side values behind the narrow lead on math reported in \cref{sec:main}.
The $40$ source problems of the math family separate by outcome: the injected prefix changes the generated answer in $23$, both variants answer correctly in $13$, both answer incorrectly in $2$, the prefix changes the answer the other way in one, and one generated response is truncated and cannot be judged.
\Cref{tab:math_pairs} reports the $23$ pairs in which the misleading prefix produces a wrong answer while the same problem with a correct prefix is answered correctly.
The two sides generate different answers, so each is scored against its own fixed target, giving a paired comparison of the two sides.
Recall@20\% and SB$\alpha$-NDCG@10 exist only on the misleading side, which carries the error-source annotation.
\textsc{TEMPO} leads every faithfulness column on both sides, by $0.034$ AUC against DePASS on the misleading side and by $0.036$ on the correct side, and AttriBoT leads recall and NDCG on the misleading side (\cref{app:mcq} reports the corresponding split for the multiple-choice family).

\begin{table}[!ht]
\centering
\caption{Math on Qwen3-8B over the 23 source problems whose injected misleading prefix changes the generated answer; each side is scored against its own generated target. Recall@20\% and SB$\alpha$-NDCG@10 are reported only for the misleading side, which carries the error-source annotation. Best per column in bold.}
\label{tab:math_pairs}

\begingroup
\tabsizeScript
\tabsetup

\setlength{\tabcolsep}{1pt}

\begin{tabularx}{\linewidth}{L{36pt} V S{0.98} S{0.98} S{0.98} S{0.98} S{0.98} S{1.18} V S{0.98} S{0.98} S{0.98} S{0.98}}
\toprule[\tabruleheavy]
& \multicolumn{6}{cV}{\cellcolor{attrHead}\textbf{Misleading prefix (wrong answer)}} & \multicolumn{4}{c}{\cellcolor{attrHead}\textbf{Correct prefix (correct answer)}} \\
Method & AUC$\uparrow$ & D@10\%$\uparrow$ & D@20\%$\uparrow$ & D@30\%$\uparrow$ & R@20\%$\uparrow$ & NDCG@10$\uparrow$ & AUC$\uparrow$ & D@10\%$\uparrow$ & D@20\%$\uparrow$ & D@30\%$\uparrow$ \\
\midrule[\tabrulelight]
IFR & 0.859 & 0.578 & 0.703 & 0.828 & 0.255 & 0.106 & 0.877 & 0.590 & 0.703 & 0.848 \\
FlashTrace & 0.866 & 0.587 & 0.731 & 0.840 & 0.267 & 0.090 & 0.888 & 0.590 & 0.768 & 0.852 \\
Grad$\times$Input & 0.641 & 0.338 & 0.416 & 0.504 & 0.175 & 0.063 & 0.631 & 0.230 & 0.379 & 0.506 \\
IG & 0.853 & 0.588 & 0.718 & 0.817 & 0.428 & 0.241 & 0.893 & 0.654 & 0.760 & 0.862 \\
DePASS & 0.871 & 0.646 & 0.807 & 0.861 & 0.428 & 0.157 & 0.902 & 0.694 & 0.843 & 0.908 \\
AttriBoT & 0.829 & 0.667 & 0.741 & 0.783 & \textbf{0.443} & \textbf{0.262} & 0.842 & 0.702 & 0.763 & 0.776 \\
CAMAB & 0.765 & 0.371 & 0.621 & 0.667 & 0.194 & 0.107 & 0.803 & 0.413 & 0.584 & 0.690 \\
\rowcolor{tabfocus} \textsc{TEMPO} & \textbf{0.905} & \textbf{0.714} & \textbf{0.938} & \textbf{0.940} & 0.322 & 0.200 & \textbf{0.938} & \textbf{0.755} & \textbf{0.951} & \textbf{0.958} \\
\bottomrule[\tabruleheavy]
\end{tabularx}
\endgroup
\end{table}

\FloatBarrier
\subsection{MCQ: Original and Counterfactual Variants}\label{app:mcq}

This section adds the original/counterfactual split behind the MCQ columns of \cref{tab:localization} and the MCQ claim of \cref{sec:localization}.
Each MCQ source problem has an original and a counterfactual variant in which one value token is edited so that the correct option changes; both are generated, attributed and evaluated independently under padding deletion.
\Cref{tab:mcq} reports the two variants separately on all valid inputs (46 original, 48 counterfactual) and on the 45 source problems for which both variants are valid.
The two variants agree on the leaders: \textsc{TEMPO} has the highest AUC on both ($17.66$ / $17.02$) and AttriBoT the highest Recall@20\% on both ($0.72$ / $0.73$), while the middle of the ranking moves, since DePASS and Grad$\times$Input swap places on recall ($0.244$ against $0.242$ on the original variant, $0.173$ against $0.289$ on the counterfactual).
The information-flow methods recover almost none of the decisive value ($\le 0.04$ recall) on either variant.
On NDCG@10 the two variants differ: AttriBoT leads on the counterfactual variant ($0.698$ against \textsc{TEMPO}'s $0.649$), while on the original variant \textsc{TEMPO} leads ($0.665$ against $0.646$).
The split therefore leaves the leader of each axis unchanged and moves only the middle of the ranking, which is the same divergence between the two axes that \cref{sec:localization} reports.

\begin{table}[!ht]
\centering
\caption{MCQ on Qwen3-8B by variant. Each AUC cell reports two values, all valid inputs / the 45 source problems for which both variants are valid; Recall@20\% and SB$\alpha$-NDCG@10 are on all valid inputs (46 original, 48 counterfactual). Best per column in bold, counting both values of an AUC cell, and a column whose best value is attained by more than one method is left unbolded.}
\label{tab:mcq}

\begingroup
\tabsizeFootnote
\tabsetup

\begin{tabularx}{\linewidth}{L{60pt} V RRR V RRR}
\toprule[\tabruleheavy]
 & \multicolumn{3}{cV}{\cellcolor{attrHead}\textbf{Original (46; paired 45)}} & \multicolumn{3}{c}{\cellcolor{attrHead}\textbf{Counterfactual (48; paired 45)}} \\
Method & AUC & R@20\% & NDCG & AUC & R@20\% & NDCG \\
\midrule[\tabrulelight]
IFR~\citep{ferrando2024information} & 3.89 / 3.87 & 0.000 & 0.000 & 3.29 / 3.41 & 0.011 & 0.000 \\
FlashTrace~\citep{pan2026flashtrace} & 3.97 / 3.95 & 0.039 & 0.000 & 3.58 / 3.71 & 0.016 & 0.000 \\
Grad$\times$Input~\citep{ancona2018towards} & 4.98 / 4.93 & 0.242 & 0.046 & 4.57 / 4.68 & 0.289 & 0.030 \\
IG~\citep{sundararajan2017axiomatic} & 6.15 / 6.12 & 0.320 & 0.104 & 6.52 / 6.84 & 0.388 & 0.075 \\
DePASS~\citep{hong2025depass} & 3.48 / 3.48 & 0.244 & 0.038 & 3.82 / 3.85 & 0.173 & 0.026 \\
AttriBoT~\citep{liu2025attribot} & 11.12 / 11.16 & \textbf{0.719} & 0.646 & 11.05 / 11.47 & \textbf{0.725} & \textbf{0.698} \\
CAMAB~\citep{pan2026camab} & 4.15 / 4.06 & 0.098 & 0.000 & 3.59 / 3.73 & 0.057 & 0.000 \\
\rowcolor{tabfocus} \textsc{TEMPO} & \textbf{17.66} / \textbf{17.81} & 0.669 & \textbf{0.665} & \textbf{17.02} / \textbf{17.42} & 0.644 & 0.649 \\
\bottomrule[\tabruleheavy]
\end{tabularx}
\endgroup
\end{table}

\FloatBarrier
\subsection{Held-Out Source Problems}\label{app:extension}

This section supplies the construction of the extension set, its per-task values and the paired differences behind the extension-set claim of \cref{sec:main}.
The extension set removes every input whose source problem was used to select the decoder, leaving 400 inputs from 240 sources, of which 335 have a valid faithfulness target and 305 also have annotations.
No hyper-parameter was changed, so the frozen configuration is evaluated on source problems that decoder selection did not use.
\Cref{tab:extension} reports the four-task macro on this set (\cref{sec:main}).

\begin{table}[!ht]
\centering
\caption{Extension set (Qwen3-8B, decoder-selection sources removed), four-task macro. Faithfulness on 335 inputs; localization on 305. Best per column in bold, and a column whose best value is attained by more than one method is left unbolded.}
\label{tab:extension}

\begingroup
\tabsizeFootnote
\tabsetup

\begin{tabularx}{\linewidth}{L{46pt} V RRRR V RR V R}
\toprule[\tabruleheavy]
Method & \cellcolor{attrHead}AUC & \cellcolor{attrHead}Drop@10\% & \cellcolor{attrHead}Drop@20\% & \cellcolor{attrHead}Drop@30\% & \cellcolor{attrHead}Recall@20\% & \cellcolor{attrHead}NDCG@10 & \cellcolor{attrHead}Time (s) \\
\midrule[\tabrulelight]
IFR & 5.45 & 5.36 & 5.35 & 5.44 & 0.431 & 0.433 & 3.31 \\
FlashTrace & 5.46 & 5.36 & 5.40 & 5.79 & 0.421 & 0.429 & 0.39 \\
Grad$\times$Input & 4.33 & 3.28 & 3.98 & 4.35 & 0.264 & 0.206 & \textbf{0.17} \\
IG & 6.53 & 6.97 & 7.11 & 7.41 & 0.461 & 0.418 & 84.6 \\
DePASS & 5.74 & 6.29 & 6.20 & 6.04 & 0.393 & 0.419 & 69.3 \\
AttriBoT & 6.84 & 7.97 & 7.61 & 7.46 & \textbf{0.530} & \textbf{0.636} & 44.5 \\
CAMAB & 5.54 & 4.52 & 5.47 & 5.68 & 0.209 & 0.197 & 3.28 \\
\rowcolor{tabfocus} \textsc{TEMPO} & \textbf{9.92} & \textbf{12.18} & \textbf{14.24} & \textbf{13.02} & 0.356 & 0.420 & 13.1 \\
\bottomrule[\tabruleheavy]
\end{tabularx}
\endgroup
\end{table}

Per task, \textsc{TEMPO}'s AUC on this set is $7.93$ (NIAH, 161 inputs; best baseline DePASS $7.02$), $13.51$ (multi-hop, 41; IG $12.07$), $0.508$ (math, 59; DePASS $0.478$) and $17.72$ (MCQ, 74; AttriBoT $11.30$).
The paired macro AUC differences are $+3.08$ $[2.62,\,3.56]$ against AttriBoT, $+0.97$ $[0.75,\,1.19]$ against the search-only ordering and $+2.08$ $[1.79,\,2.37]$ against the query-matching control.

\FloatBarrier
\subsection{Search-Seed Stability}\label{app:seeds}

Three additional search seeds (20260924, 20260925, 20260926) were run alongside the original seed (20260917) on the 80 inputs used to select the decoder (68 valid faithfulness inputs, 70 localization inputs per seed), with the generated targets, search hyper-parameters, intervention and decoder held fixed; only the search's random draws change (\cref{sec:main}).
\Cref{tab:seeds} reports every seed with its per-task dispersion, the per-seed values behind the stability claim of \cref{sec:main}.
The four-seed macro AUC is $10.17\pm0.28$ (sample SD; range $9.80$--$10.44$); the largest task-level dispersion is on MCQ (SD $1.06$), the smallest on math (SD $0.011$).
The paired macro AUC difference against the search-only ordering is positive for every seed: $+1.15$, $+0.64$, $+1.06$ and $+0.76$.
The search is stable across seeds for a fixed generation and a fixed input set; a seed SD is not a bootstrap interval.

\begin{table}[!ht]
\centering
\caption{Search-seed stability on the 80 inputs used to select the decoder (Qwen3-8B). Macro over four tasks; the search-only column gives the same seed's search-only ordering. $\Delta$AUC is printed as computed from the underlying values, so at the printed precision it need not equal the difference of the two AUC columns. The $10.44$ of seed 20260917 is this stability run. Best value per column among the four seed rows in bold (higher is better in every column); the Mean $\pm$ SD row is a summary of the seeds and is not bolded.}
\label{tab:seeds}

\begingroup
\tabsizeScript
\tabsetup

\begin{tabularx}{\linewidth}{L{38pt} V RRRR V RR V RR}
\toprule[\tabruleheavy]
Seed & \cellcolor{attrHead}AUC & \cellcolor{attrHead}D@10\% & \cellcolor{attrHead}D@20\% & \cellcolor{attrHead}D@30\% & \cellcolor{attrHead}R@20\% & \cellcolor{attrHead}NDCG@10 & \cellcolor{attrHead}Search-only AUC & \cellcolor{attrHead}$\Delta$AUC \\
\midrule[\tabrulelight]
20260917 & \textbf{10.44} & \textbf{12.25} & 14.35 & \textbf{13.48} & \textbf{0.362} & 0.398 & 9.29 & {\boldmath$+1.15$} \\
20260924 & 9.80 & 12.10 & 14.12 & 12.58 & 0.335 & \textbf{0.410} & 9.15 & $+0.64$ \\
20260925 & 10.33 & 11.89 & \textbf{14.41} & 13.45 & 0.339 & 0.403 & 9.27 & $+1.06$ \\
20260926 & 10.13 & 11.31 & 14.40 & 13.41 & 0.354 & 0.376 & \textbf{9.37} & $+0.76$ \\
\midrule[\tabrulelight]
Mean $\pm$ SD & $10.17\pm0.28$ & & & & & & & \\
\bottomrule[\tabruleheavy]
\end{tabularx}
\endgroup
\end{table}

Per task, the four-seed AUC means and SDs are NIAH $8.43\pm0.17$, multi-hop $16.09\pm0.29$, math $0.987\pm0.011$ and MCQ $15.18\pm1.06$.

\FloatBarrier
\subsection{Efficiency and Short-Input Timing}\label{app:efficiency}

This section adds the per-task times and the access requirement of every method behind the time claim of \cref{sec:main}.

\begin{table}[!ht]
\centering
\caption{Attribution time per input in seconds on Qwen3-8B, by task and as the four-task macro (per-task rows of \cref{tab:pertask}), with macro AUC from \cref{tab:main}. Macro times are computed from the unrounded per-task values, so at printed precision they need not equal their mean. Times are single-run wall-clock measurements on shared hardware, attribution only. Bold marks the fastest macro time and the highest macro AUC; the fastest time in each per-task column is bolded as well.}
\label{tab:efficiency}

\begingroup
\tabsizeSmall
\tabsetup

\begin{tabularx}{\linewidth}{L{46pt} L{36pt} V RRRR V RR}
\toprule[\tabruleheavy]
Method & Access & \cellcolor{attrHead}NIAH & \cellcolor{attrHead}Multi-hop & \cellcolor{attrHead}Math & \cellcolor{attrHead}MCQ & \cellcolor{attrHead}Macro & \cellcolor{attrHead}Macro AUC$\uparrow$ \\
\midrule[\tabrulelight]
IFR & internals & 2.84 & 0.23 & 9.87 & 0.15 & 3.27 & 5.58 \\
FlashTrace & internals & 0.67 & 0.18 & 0.29 & 0.35 & 0.37 & 5.61 \\
Grad$\times$Input & gradients & \textbf{0.33} & \textbf{0.11} & \textbf{0.12} & \textbf{0.10} & \textbf{0.17} & 4.41 \\
IG & gradients & 198.7 & 38.0 & 38.5 & 57.6 & 83.2 & 6.64 \\
DePASS & internals & 244.4 & 9.45 & 16.6 & 5.84 & 69.1 & 5.92 \\
AttriBoT & scoring & 162.2 & 6.10 & 5.22 & 3.85 & 44.3 & 6.84 \\
CAMAB & scoring & 6.06 & 2.16 & 2.47 & 2.15 & 3.21 & 5.64 \\
\rowcolor{tabfocus} \textsc{TEMPO} & scoring & 24.4 & 8.68 & 9.91 & 8.56 & 12.9 & \textbf{10.00} \\
\bottomrule[\tabruleheavy]
\end{tabularx}
\endgroup
\end{table}

\Cref{tab:efficiency} reports attribution time against faithfulness for every method.
\textsc{TEMPO} takes $12.9$\,s per input on average, of which decoding is about $9$\,ms.
This is $3.4\times$ less than the AttriBoT implementation ($44.3$\,s), $5.4\times$ less than DePASS ($69.1$\,s) and $6.5\times$ less than IG ($83.2$\,s); on NIAH the gap widens to $162$--$244$\,s for those three.
FlashTrace, Grad$\times$Input, IFR and CAMAB are faster; \textsc{TEMPO} is the cheapest model-agnostic method that is at least as faithful as the strongest baseline, and its cost is a fixed number of scoring calls, independent of the number of sources.
A second timing workload on Llama-3.1-8B, twenty inputs whose user text is truncated to $256$ tokens, with $16$-token targets and one CUDA-synchronised measurement per method and input (\cref{app:llama}), gives the short-input end of the picture: \textsc{TEMPO} takes $5.75$\,s against $74.6$\,s for IG, while AttriBoT ($2.70$\,s) and DePASS ($4.20$\,s) are cheaper when the number of sources is this small.

\FloatBarrier
\subsubsection{Timing on Llama-3.1-8B}\label{app:llama}

This section adds the per-task and macro times behind the time claim of \cref{sec:main}, measured on a second model family and on short inputs.
To place every method, including IG, on one timing workload outside the Qwen family, we time the first five inputs of each task in the 80-input plan (20 inputs) on the base meta-llama/Llama-3.1-8B checkpoint with a completion template, on an NVIDIA RTX PRO 6000 Blackwell Max-Q GPU.
User text is truncated to at most 256 tokens and re-encoded, generation is capped at 16 tokens, all methods share the same frozen generated prefix, and each pair of method and input has one warm-up scoring call and one CUDA-synchronised timed measurement (loading, generation and warm-up excluded; original method budgets; DePASS with $4\times4$ tiling).
Answer filtering and the option-only MCQ target are not applied to this timing workload, and the truncation removes task evidence, so the workload measures computational cost on short inputs only.
\Cref{tab:llama} reports the per-task and macro times and their spread across inputs.

\begin{table}[!ht]
\centering
\caption{Attribution time in seconds on Llama-3.1-8B, 20 short inputs (five per task; prompts of 133--272 tokens, targets of 3--16 tokens). SD is across inputs, not across repetitions. Bold marks the fastest macro time and the fastest time in each per-task column.}
\label{tab:llama}

\begingroup
\tabsizeFootnote
\tabsetup

\begin{tabularx}{\linewidth}{L{62pt} V RRRR V RR}
\toprule[\tabruleheavy]
Method & \cellcolor{attrHead}NIAH & \cellcolor{attrHead}Multi-hop & \cellcolor{attrHead}Math & \cellcolor{attrHead}MCQ & \cellcolor{attrHead}Macro & \cellcolor{attrHead}SD (20 inputs) \\
\midrule[\tabrulelight]
IFR~\citep{ferrando2024information} & 0.40 & 0.35 & 0.21 & 0.30 & 0.32 & 0.10 \\
FlashTrace~\citep{pan2026flashtrace} & 0.15 & 0.14 & 0.11 & 0.13 & 0.13 & 0.02 \\
Grad$\times$Input~\citep{ancona2018towards} & \textbf{0.09} & \textbf{0.07} & \textbf{0.06} & \textbf{0.07} & \textbf{0.07} & 0.02 \\
IG~\citep{sundararajan2017axiomatic} & 104.14 & 82.08 & 59.85 & 52.16 & 74.56 & 31.54 \\
DePASS~\citep{hong2025depass} & 5.12 & 5.10 & 2.17 & 4.43 & 4.20 & 1.29 \\
AttriBoT~\citep{liu2025attribot} & 3.38 & 3.34 & 1.27 & 2.82 & 2.70 & 0.91 \\
CAMAB~\citep{pan2026camab} & 1.57 & 1.58 & 1.03 & 1.40 & 1.39 & 0.26 \\
\rowcolor{tabfocus} \textsc{TEMPO} & 6.47 & 6.52 & 4.26 & 5.75 & 5.75 & 1.05 \\
\bottomrule[\tabruleheavy]
\end{tabularx}
\endgroup
\end{table}

IG completed all 20 inputs; 18 met its joint convergence criterion and two NIAH inputs reached the 512-node budget (509 nodes evaluated) without converging, and their times are included.
The five NIAH records yield four distinct encoded prompts after truncation.
On this short workload \textsc{TEMPO} costs $5.75$\,s against $74.6$\,s for IG: with $\le 272$ prompt tokens, leave-one-out needs at most a few hundred forward passes, fewer than \textsc{TEMPO}'s fixed budget of 160 candidate scores, whereas on the full-length NIAH inputs of \cref{app:efficiency} the same methods cost $162$--$244$\,s against $24$\,s.

\FloatBarrier
\subsection{Decoder Ablation}\label{app:ablation}

This section adds the per-task breakdown of the two \textsc{TEMPO} variants and their paired differences behind the decoder-ordering comparison of \cref{sec:ablations} and \cref{fig:ablation}.
To isolate the contribution of text-enhanced decoding we order the \emph{same} search output without text structure: the searched set $A_0$ first, then all remaining units, each block sorted by the proposal weight $p_i$ (``search only''; this is the anchor-first ordering of the underlying mask-search method~\citep{gu2026trace} adapted to text units).
Because both orderings share $A_0$, Drop@20\% and Recall@20\% are identical on every input (\cref{sec:tempo}); the comparison therefore measures ordering quality inside and beyond the searched set.

\begin{table}[!ht]
\centering
\caption{Search-only ordering, \textsc{TEMPO} and the query-matching control on Qwen3-8B (same search output; 403 faithfulness inputs, 433 localization inputs). Macro and per-task values; Drop@20\% and Recall@20\% coincide for the two \textsc{TEMPO} variants by construction. Bold marks the higher of the two \textsc{TEMPO} variants and a column whose two values are equal is left unbolded; the control is listed for the three-way comparison. Its row uses the same metric-specific cohorts as the ablation; \cref{tab:control} compares it with \textsc{TEMPO} on the joint cohort.}
\label{tab:ablation}

\begingroup
\tabsizeAppendix
\tabsetup

\begin{tabularx}{\linewidth}{L{84pt} V RRRRRRR}
\toprule[\tabruleheavy]
 & \multicolumn{7}{c}{\cellcolor{attrHead}\textbf{Macro}} \\
Ordering
 & AUC & D@10\% & D@20\% & D@30\% & R@20\% & NDCG@10 & Time (s) \\
\midrule[\tabrulelight]

Search only
 & 9.00 & 11.96 & 14.24 & 12.86 & 0.358 & 0.414 & 12.9 \\
\rowcolor{attrShade}
\textsc{TEMPO}
 & \textbf{10.00} & \textbf{12.17} & 14.24 & \textbf{13.08} & 0.358 & 0.414 & 12.9 \\

Query-matching control
 & 7.88 & 12.07 & 12.80 & 10.99 & 0.432 & 0.560 & 12.9 \\
\midrule[\tabrulemid]
 & \multicolumn{7}{c}{\cellcolor{attrHead}\textbf{NIAH}} \\
Search only
 & 7.66 & 8.41 & 9.59 & 9.01 & 0.273 & 0.469 & 24.4 \\
\rowcolor{attrShade}
\textsc{TEMPO}
 & \textbf{8.00} & \textbf{8.66} & 9.59 & \textbf{9.09} & 0.273 & 0.469 & 24.4 \\

Query-matching control
 & 7.10 & 8.80 & 8.65 & 7.23 & 0.440 & 0.868 & 24.4 \\
\midrule[\tabruleblock]
 & \multicolumn{7}{c}{\cellcolor{attrHead}\textbf{Multi-hop}} \\
Search only
 & 13.54 & 15.92 & 18.52 & 16.97 & 0.249 & 0.342 & 8.7 \\
\rowcolor{attrShade}
\textsc{TEMPO}
 & \textbf{14.04} & \textbf{16.27} & 18.52 & \textbf{17.11} & 0.249 & 0.342 & 8.7 \\

Query-matching control
 & 12.33 & 15.80 & 16.68 & 15.26 & 0.345 & 0.483 & 8.7 \\
\midrule[\tabruleblock]
 & \multicolumn{7}{c}{\cellcolor{attrHead}\textbf{Math}} \\
Search only
 & 0.620 & 0.480 & 0.639 & \textbf{0.647} & 0.254 & 0.189 & 9.9 \\
\rowcolor{attrShade}
\textsc{TEMPO}
 & \textbf{0.629} & \textbf{0.490} & 0.639 & 0.644 & 0.254 & \textbf{0.189} & 9.9 \\

Query-matching control
 & 0.597 & 0.468 & 0.583 & 0.602 & 0.277 & 0.210 & 9.9 \\
\midrule[\tabruleblock]
 & \multicolumn{7}{c}{\cellcolor{attrHead}\textbf{MCQ}} \\
Search only
 & 14.17 & 23.04 & 28.23 & 24.81 & 0.656 & 0.656 & 8.6 \\
\rowcolor{attrShade}
\textsc{TEMPO}
 & \textbf{17.33} & \textbf{23.25} & 28.23 & \textbf{25.49} & 0.656 & \textbf{0.656} & 8.6 \\

Query-matching control
 & 11.50 & 23.22 & 25.31 & 20.85 & 0.667 & 0.680 & 8.6 \\
\bottomrule[\tabruleheavy]
\end{tabularx}
\endgroup
\end{table}

\paragraph{Paired differences.}
The macro AUC difference (\textsc{TEMPO} minus search only) is $+1.00$ ($+11.2\%$) with a source-clustered bootstrap $95\%$ interval of $[0.81,\,1.20]$; Drop@10\% changes by $+0.20$ $[-0.03,\,0.45]$ and Drop@30\% by $+0.22$ $[0.03,\,0.44]$; Drop@20\% and Recall@20\% are identical on every input; and SB$\alpha$-NDCG@10 differs by $+0.0003$ $[-0.002,\,0.002]$ on the 433 localization inputs: fixing saturated units at their proposal-order ranks preserves the top-rank agreement of the proposal-weight order while the bundle ordering improves the rest of the curve.
On the 363-input joint cohort the AUC difference is $+1.00$ $[0.81,\,1.21]$, and on the extension set $+0.97$ $[0.75,\,1.19]$.
Without the saturation rule the decoder gave an AUC difference of $+0.89$ $[0.70,\,1.08]$ and lowered NDCG@10 by $0.136$; the rule recovers the top-rank agreement and adds $+0.11$ $[0.08,\,0.15]$ AUC over that revision.
The saturation threshold $p_i>0.9$ is fixed across every reported result.
Across four search seeds the difference is $+1.15$, $+0.64$, $+1.06$ and $+0.76$ (\cref{app:seeds}).

\paragraph{Query-matching control vs.\ search only.}
Relative to the search-only ordering, the control changes AUC by $-1.11$ $[-1.27,-0.95]$ ($-12.4\%$), Drop@20\% by $-1.44$ $[-1.64,-1.24]$, Recall@20\% by $+0.074$ $[+0.064,+0.086]$ ($+20.7\%$) and SB$\alpha$-NDCG@10 by $+0.146$ $[+0.127,+0.165]$ ($+35.2\%$).
These differences are computed on the metric-specific cohorts of \cref{sec:setup}: the AUC and Drop@20\% differences on the 403-input faithfulness cohort, the Recall@20\% and SB$\alpha$-NDCG@10 differences on the 433-input localization cohort.
\Cref{tab:control} reports this control against \textsc{TEMPO} rather than against the search-only ordering, and the cohort of each row is given where the control is discussed (\cref{sec:control}).

\begin{table}[!ht]
\centering
\caption{Plotted coordinates of \cref{fig:scatter} on Qwen3-8B: signed-drop AUC and Recall@20\% per task, with the query-matching control. Best per column among the eight methods in bold; the control is shown because the arrow of \cref{fig:scatter} is drawn to it and is not ranked. On NIAH and multi-hop the \textsc{TEMPO} recall values are joint-cohort, so they differ from \cref{tab:pertask}.}
\label{tab:axes}

\begingroup
\tabsizeAppendix
\tabsetup

\begin{tabularx}{\linewidth}{L{84pt} V RR V RR V RR V RR}
\toprule[\tabruleheavy]
 & \multicolumn{2}{cV}{\cellcolor{attrHead}\textbf{NIAH}}
 & \multicolumn{2}{cV}{\cellcolor{attrHead}\textbf{Multi-hop}}
 & \multicolumn{2}{cV}{\cellcolor{attrHead}\textbf{Math}}
 & \multicolumn{2}{c}{\cellcolor{attrHead}\textbf{MCQ}} \\
Method
 & AUC$\uparrow$ & R@20\%$\uparrow$
 & AUC$\uparrow$ & R@20\%$\uparrow$
 & AUC$\uparrow$ & R@20\%$\uparrow$
 & AUC$\uparrow$ & R@20\%$\uparrow$ \\
\midrule[\tabrulelight]

IFR~\citep{ferrando2024information}
 & 6.36 & \textbf{0.891}
 & 11.79 & \textbf{0.520}
 & 0.592 & 0.308
 & 3.58 & 0.006 \\

FlashTrace~\citep{pan2026flashtrace}
 & 6.18 & 0.849
 & 11.91 & 0.488
 & 0.597 & 0.326
 & 3.77 & 0.027 \\

Grad$\times$Input~\citep{ancona2018towards}
 & 5.36 & 0.332
 & 7.07 & 0.331
 & 0.442 & 0.193
 & 4.77 & 0.266 \\

IG~\citep{sundararajan2017axiomatic}
 & 6.98 & 0.763
 & 12.63 & 0.392
 & 0.592 & 0.362
 & 6.34 & 0.355 \\

DePASS~\citep{hong2025depass}
 & 7.06 & 0.614
 & 12.37 & 0.357
 & 0.605 & 0.368
 & 3.65 & 0.208 \\

AttriBoT~\citep{liu2025attribot}
 & 6.65 & 0.543
 & 9.08 & 0.452
 & 0.571 & \textbf{0.375}
 & 11.08 & \textbf{0.722} \\

CAMAB~\citep{pan2026camab}
 & 6.59 & 0.309
 & 11.57 & 0.255
 & 0.538 & 0.197
 & 3.87 & 0.077 \\
\rowcolor{attrShade}
\textsc{TEMPO}
 & \textbf{8.00} & 0.277
 & \textbf{14.04} & 0.250
 & \textbf{0.629} & 0.254
 & \textbf{17.33} & 0.656 \\

Query-matching control
 & 7.10 & 0.440
 & 12.33 & 0.345
 & 0.597 & 0.277
 & 11.50 & 0.667 \\
\bottomrule[\tabruleheavy]
\end{tabularx}
\endgroup
\end{table}

\FloatBarrier
\subsection{Code Generation}\label{app:code}

This section adds the pool construction and the interval detail behind the code-generation paragraph of \cref{sec:code} and the table \cref{tab:code}.
For code we use the evaluation protocol of FlashTrace~\citep{pan2026flashtrace} on our own pool: one greedy non-thinking generation per exercise capped at $2048$ tokens, keeping only the programs that pass all their reference tests, with the entire generated program as the target.
The pool is the Exercism Python track at revision \texttt{1f6aab8}: of the $140$ exercises sampled with a fixed seed, $48$ of the $139$ evaluable generations passed all their reference tests, and one exercise is excluded because its reference test is skipped.
Code attribution has no reference evidence, so only faithfulness is reported (\cref{tab:code}).

The AUC interval against FlashTrace is $+0.028$ $[-0.054,\,0.110]$ and includes zero, that against AttriBoT is $+0.197$ $[0.127,\,0.274]$ and does not, and the search-only ordering is within $0.012$ $[-0.011,\,0.036]$ of \textsc{TEMPO} on this set.
\FloatBarrier

\section{Experimental Setup Details}\label{app:setup}

This appendix gives the baseline configurations, the data construction and cohorts, the annotation conventions and the protocol details behind the setup of \cref{sec:setup}.

\paragraph{Baselines.}
The baselines span four families: IFR~\citep{ferrando2024information} and FlashTrace~\citep{pan2026flashtrace} (information flow), Grad$\times$Input~\citep{ancona2018towards} and Integrated Gradients (IG)~\citep{sundararajan2017axiomatic}, DePASS~\citep{hong2025depass} (decomposition), and AttriBoT~\citep{liu2025attribot} and CAMAB~\citep{pan2026camab} (perturbation).
FlashTrace is run with one recursion and IFR through the token-wise path of the same implementation; IG uses adaptive Simpson integration in fp32.
AttriBoT is run as its lossless prefix-cached token leave-one-out component, without the hierarchical, proxy-model and pruning approximations of the original; CAMAB uses linear Thompson sampling for $40$ rounds.
Implementation sources and adaptations are listed in \cref{app:implementation}.

\paragraph{Data.}
The four task families comprise NIAH (100 short-needle and 100 long-needle variants sharing source problems), multi-hop QA over fictional passages (100), math problems with an injected misleading reasoning prefix (80: 40 original/counterfactual pairs), and counterfactual multiple choice in which exactly one value token flips the answer (100: 50 pairs), giving 480 inputs from 290 source problems.
NIAH, multi-hop and MCQ are synthetic diagnostics, so we call their labels \emph{reference-evidence annotations} rather than human annotations.
Of the 473 inputs for which every method produced an attribution, 403 have a valid fixed target for faithfulness (NIAH 179, multi-hop 51, math 79, MCQ 94; wrong answers are excluded from faithfulness but not from localization), 433 have applicable annotations, and 363 have both.
Each metric is reported on its own cohort with its $n$; the joint cohort is used wherever two axes are compared on the same inputs. Each family follows the format of a published benchmark: NIAH-style long-context retrieval with RULER-style haystacks~\citep{hsieh2024ruler}, bridging and comparison multi-hop QA in the format of HotpotQA~\citep{yang2018hotpotqa} and 2WikiMultiHopQA~\citep{ho2020twowiki}, math word problems whose difficulty follows the MATH scale~\citep{hendrycks2021math}, and four-option counterfactual multiple choice in the format of MMLU~\citep{hendrycks2021mmlu}; all four families were generated for this release except the math family, which is the \texttt{math-attr}~v2 release copied verbatim.

\paragraph{Annotations.}
Reference evidence is released as span sets over the input, one description per family.
NIAH marks the needle sentence in full and, separately, the value inside it, so the same input supports a segment-level and a token-level reading; the pool varies needle length ($11$--$23$ versus $53$--$65$ proxy tokens on matched haystacks), needle kind (number, identifier or word), haystack style (prose or noise), insertion depth ($0.1$ to $0.9$ of the document) and the presence of distractor values.
Multi-hop marks the two or three support sentences, the bridging entity and the answer token, over eight fictional passages per context.
Math keeps the annotations of the source problems unchanged, with the source span of the injected prefix and a hidden unit decomposition separating the numerical-variation and condition-alteration subsets.
Counterfactual multiple choice marks the decisive value tokens and records the edit that separates the two variants.
Annotations never enter attribution: the evaluator is kept out of the attribution path, no method sees two variants of one problem together, and all variants of a problem stay in one split.

\paragraph{Protocol.}
The target is scored in batches of four with replay checks.
Time is attribution only (search plus decoding for \textsc{TEMPO}), excluding generation and evaluation, measured on shared hardware.
Macro averages give the four tasks equal weight, pooling the two NIAH variants.
Confidence intervals are $95\%$ percentile intervals from a paired bootstrap (2{,}000 replicates) that resamples source problems, stratified by task, so paired variants are never treated as independent; each replicate recomputes both methods on the same resampled inputs, and the intervals describe sampling uncertainty for the selected decoder.
The paired macro AUC difference against the remaining baselines is IG $+3.37$ $[3.01,\,3.74]$, DePASS $+4.08$ $[3.62,\,4.52]$, FlashTrace $+4.39$ $[3.95,\,4.86]$ and CAMAB $+4.36$ $[3.94,\,4.77]$, the same cohorts and construction as the AttriBoT differences reported in \cref{sec:main}.
Against AttriBoT the macro Drop@10/20/30\% values are $55.8\%$, $89.4\%$ and $74.4\%$ higher.
Search stability is reported separately over four search seeds (\cref{app:seeds}).
The \emph{extension} set of \cref{app:extension} contains the 335 faithfulness inputs from the 240 source problems not used to select the decoder. The Time column of \cref{tab:main} reports attribution time only, measured on all 473 inputs on which every method produced an attribution rather than on the faithfulness cohort. The tables bold the best value in each column and leave a column unbolded when its best value is attained by more than one method, and macro cells come from the unrounded per-task values, so at printed precision a macro cell need not equal the mean of its column.

\section{Metric Definitions}\label{app:metrics}

\paragraph{Faithfulness.}
Let $C$ be the total token cost of the intervention units $U$ of \cref{sec:prelim}, with $C=\sum_i c_i$, and let $\beta_1<\dots<\beta_{20}$ be the budget grid below, each $\beta_j$ a fraction of $C$.
Write $\beta_0=0$ for the empty-set baseline and $P_\pi(\beta_j C)$ for the strict prefix of \cref{sec:prelim} at that budget.
With $\mathrm{cost}(S)=\sum_{i\in S}c_i$ the token cost of a unit set $S\subseteq U$, and with $\rho_0=0$ and $\rho_j=\mathrm{cost}(P_\pi(\beta_j C))/C$ the fraction actually deleted, the signed-drop AUC is the trapezoid area
\begin{equation}
\mathrm{AUC}(\pi)=\sum_{j=1}^{20}\left(\rho_j-\rho_{j-1}\right)\frac{F(P_\pi(\beta_{j-1}C))+F(P_\pi(\beta_j C))}{2},
\label{eq:auc}
\end{equation}
and $\mathrm{Drop}@k\%=F(P_\pi(kC/100))$.
Both are normalized per target token by \cref{eq:score}, so they are comparable across inputs of one model but not across models~\citep{edin2025naopc}.
We hold the replacement operator fixed across all methods and interpret scores comparatively, since deletion scores are known to depend on the operator and to place the model on out-of-distribution inputs~\citep{hooker2019benchmark,hase2021ood,basu2026ice}.

\paragraph{Budget grid.}
The 20 non-zero budgets are $0.1$, $0.2$, $0.4$, $0.8$, $1.5$, $2.5$, $4$, $6$, $8$, $10$, $15$, $20$, $25$, $30$, $40$, $50$, $60$, $70$, $85$ and $100$ percent of $C$.
Each budget is therefore a fraction of the total token cost of the intervention units, the same object as the searched budget $b_0=\lfloor 0.2\,C\rfloor$ of \cref{sec:tempo}.
The strict-prefix rule of \cref{sec:prelim} takes units from the front of the ranking until the next unit would carry the deleted cost past that fraction, so a budget can be left partly unspent when an indivisible atom does not fit, and the realized fraction $\rho_j$ is the cumulative token cost of the selected prefix divided by $C$, the abscissa in \cref{eq:auc}.
Duplicate deletion sets across budgets or methods are scored once.

\paragraph{Span-balanced $\alpha$-NDCG.}
For non-overlapping evidence spans $E_1,\dots,E_m$ inside the candidate region (the perturbable part of the input, that is, the union of the intervention units $U$ of \cref{sec:prelim}), define the coverage of a selected set $S$ as
\begin{equation}
G_\alpha(S)=\frac{1}{m}\sum_{j=1}^{m}\frac{1-(1-\alpha)^{|S\cap E_j|}}{1-(1-\alpha)^{|E_j|}},
\end{equation}
so every span contributes at most $1/m$ and repeated hits inside one span have geometrically decreasing gain.
With $S_r$ the first $r$ units of the ranking, $N=|U|$ the number of ranked units, and $g_r=G_\alpha(S_r)-G_\alpha(S_{r-1})$,
\begin{equation}
\mathrm{SB}\alpha\text{-NDCG}@k=\frac{\sum_{r=1}^{\min(k,N)} g_r/\log_2(r+1)}{\mathrm{IDCG}_\alpha@k},
\end{equation}
where the ideal DCG merges the per-span geometric gain sequences in decreasing order, which is exact when spans do not overlap.
We use $\alpha=0.5$ and $k=10$ units; $k$ counts ranked units, while the deletion budget of \cref{eq:auc} is a separate quantity.
For MCQ, whose variants are reported in \cref{app:mcq}, the ideal ordering may be unattainable under the atomic-unit constraint, so the metric is an upper-bounded localization score.
Recall@20\% divides by all reference tokens, including any that fall outside the candidate region. The localization metrics measure \emph{plausibility}~\citep{jacovi2020towards}, not faithfulness, and the two axes are kept separate throughout.

\FloatBarrier
\subsection{Information Loss and Attribution Compatibility in AUC Metrics}\label{app:auc_diagnostics}

Our choice of the primary faithfulness metric is motivated by two diagnostic findings: the normalized AUC we tested frequently discards observed response information, while MAS additionally evaluates compatibility between attribution magnitudes and a particular deletion trajectory.

\paragraph{Clipping and irreversible suppression in normalized AUC.}
Let $L_t$ be the fixed target's log-probability after deleting a ranked prefix containing a fraction $\rho_t$ of eligible tokens.
For inputs with $L_0>L_T$, the normalized response is
\begin{equation}
z_t=\frac{L_t-L_T}{L_0-L_T},
\qquad
\bar z_t=\operatorname{clip}_{[0,1]}(z_t),
\qquad
R_t=\min_{0\leq s\leq t}\bar z_s.
\label{eq:normalized_response_audit}
\end{equation}
The reported normalized AUC integrates $R_t$.
This transformation discards information in two distinct ways.
First, clipping maps all responses below the full-deletion reference to zero and all responses above the original reference to one, removing their magnitudes.
Second, the running minimum suppresses subsequent response increases; in particular $L_\tau\leq L_T$ forces $R_t=0$ for every $t\geq\tau$, so once that threshold is crossed later observed responses no longer affect the normalized AUC, even if the model substantially recovers.

We audited these operations using the frozen curves of all 11 methods, evaluated at 20 nonzero deletion budgets plus the undeleted baseline.
The audit includes 400 inputs with positive endpoint gaps; three MCQ inputs with nonpositive gaps are excluded.
For each input and method, we counted distinct interior deletion masks, excluding both endpoints: budgets that delete no token collapse onto the same mask, so the proportions below are taken over distinct interior masks rather than over budget indices.
We measured
\begin{equation}
p_-=\Pr(z_t<0),\qquad
p_+=\Pr(z_t>1),\qquad
p_{\mathrm{sup}}=\Pr(R_t<\bar z_t),
\end{equation}
where the probabilities are taken over the distinct interior masks of one input and method pair.
Table~\ref{tab:normalization_information_loss} averages these proportions first over inputs within each task and then equally over methods.

\begin{table}[!ht]
\centering
\caption{Information discarded by the tested normalization pipeline.
The three percentages describe sampled interior masks; suppression can overlap with clipping.
$A_{\mathrm{clip}}$ integrates $\bar z_t$, whereas $A_{\mathrm{norm}}$ additionally applies the running minimum.
All areas use actual deletion fractions.}
\label{tab:normalization_information_loss}

\begingroup
\tabsizeSmall
\tabsetup

\begin{tabularx}{\linewidth}{L{58pt} V R V RRR V RR}
\toprule[\tabruleheavy]
Task & \cellcolor{attrHead}$n$ & \cellcolor{attrHead}$p_-$ & \cellcolor{attrHead}$p_+$ & \cellcolor{attrHead}$p_{\mathrm{sup}}$
 & \cellcolor{attrHead}$A_{\mathrm{clip}}$ & \cellcolor{attrHead}$A_{\mathrm{norm}}$ \\
\midrule[\tabrulelight]
NIAH & 179 & 75.4\% & 1.4\% & 9.0\% & 0.02609 & 0.02170 \\
Multi-hop & 51 & 48.9\% & 3.7\% & 28.1\% & 0.16517 & 0.08483 \\
Math & 79 & 4.6\% & 2.6\% & 25.7\% & 0.30903 & 0.29229 \\
MCQ & 91 & 49.1\% & 3.4\% & 17.6\% & 0.31997 & 0.20668 \\
\bottomrule[\tabruleheavy]
\end{tabularx}
\endgroup
\end{table}

Clipping is especially frequent on NIAH: across individual methods, between $37.6\%$ and $90.8\%$ of interior responses fall below the full-deletion reference.
For FlashTrace and the free-seed control, respectively, $89.9\%$ and $93.9\%$ of NIAH inputs reach the absorbing zero response by a deletion budget of only $1\%$; their resulting normalized AUCs are $0.00130$ and $0.00158$.
Such near-zero values compress substantially different observed responses into almost identical saturated curves.
The running minimum also removes meaningful recoveries: for the search-only ordering on multi-hop, $47.1\%$ of inputs recover to $\bar z_t>0.1$ after first reaching zero, and these recoveries are entirely hidden by $R_t$; its clip-only AUC is $0.06793$, against $0.02632$ after the running minimum, and on MCQ the corresponding values are $0.10426$ and $0.02607$.
These findings concern clipping and monotonicization rather than endpoint normalization alone: removing only the running minimum cannot recover the magnitudes already discarded by clipping.

\paragraph{MAS imposes an additional preference on score representation.}
MAS~\citep{walker2024mas} inherits the processed response $R_t$ and compares it with the remaining attribution mass,
\begin{equation}
D_t=1-\frac{\sum_{i\in S_t}w_i}{\sum_i w_i},
\qquad
C_t=\operatorname{clip}_{[0,1]}\left(R_t+|R_t-D_t|\right),
\end{equation}
before a final rescaling and integration.
Thus, even with the deletion ordering and the model responses held fixed, MAS depends on how attribution magnitudes are represented.
For a fixed response, the alignment penalty is minimized by $D_t=R_t$: the preferred magnitudes encode the processed response along this particular deletion path.
This is an additional calibration requirement on the representation of attribution magnitudes; it constrains that representation in addition to ordering quality.
The interaction with saturation makes the distinction clear: for nonnegative weights with positive total mass, $R_t=0$ implies $C_t=D_t$, so after response saturation the corrected curve depends on remaining attribution mass while ignoring subsequent model-response differences.
MAS therefore favors scores whose mass is concentrated consistently with the retained response decreases.
Our sensitivity tests show that this mismatch materially affects evaluation: keeping every deletion mask and model response unchanged, replacing signed weights by their positive parts solely for the MAS mass calculation changes the four-task macro MAS of IG from $0.5995$ to $0.2112$ and that of Grad$\times$Input from $0.7743$ to $0.4046$ (lower is better).
Moreover, IG's original remaining-mass curve leaves $[0,1]$ on $376/403$ inputs, while CAMAB triggers the nonpositive-total-mass fallback on all $403$ inputs.
These changes and fallbacks concern score compatibility, not improved deletion rankings: they establish a representation preference rather than a universal advantage for any attribution family.

\paragraph{Implication for the primary metric.}
We consequently use the signed-drop AUC of \cref{eq:auc}, that is
\begin{equation}
\operatorname{AUC}_{\mathrm{SD}}
=
\sum_{t=1}^{T}
(\rho_t-\rho_{t-1})
\frac{(L_0-L_{t-1})+(L_0-L_t)}{2m},
\end{equation}
where $m$ is the fixed target length, so the score is $F=(L_0-L_t)/m$ in the notation of \cref{eq:auc}.
It retains observed decreases, negative drops and recoveries without requiring attribution scores to form a calibrated mass decomposition.
\FloatBarrier

\section{Full Lineage and Secondary Comparisons}\label{app:related}

This section carries the classification of existing methods, the complete research lineage and the secondary comparisons behind \cref{sec:intro} and \cref{sec:related}; the nearest-neighbour relations and the differences that decide the contribution of \textsc{TEMPO} are in the body.

\paragraph{Method families.}
Existing methods fall into families distinguished by what they read from the model.
\emph{Information-flow} and \emph{decomposition} methods read the model's internal routes and are the cheapest, but each is defined over the softmax-attention forward pass~\citep{ferrando2024information,pan2026flashtrace,hong2025depass}.
\emph{Perturbation} methods need only scoring access and estimate exactly what faithfulness evaluation measures, the change in the response's log-probability when a source is removed~\citep{cohenwang2024contextcite,trinh2026knows}, at a cost growing with the number of sources.

\paragraph{Model-coupled methods.}
Model-coupled methods read internal quantities: information flow aggregates per-layer attention and feed-forward contributions into token importance~\citep{abnar2020quantifying,kobayashi2020attention,ferrando2022measuring,ferrando2024information}, FlashTrace extends this to multi-token targets and recursion through reasoning chains~\citep{pan2026flashtrace}, relevance propagation adds attention-specific rules~\citep{achtibat2024attnlrp}, decomposition propagates additive components through a fixed forward pass~\citep{hong2025depass}, and gradient and Shapley estimators are architecture-agnostic in principle but need gradients or many evaluations at LLM scale~\citep{sundararajan2017axiomatic,scott2017unified,barkan2021grad,zhao2024gradient,shapley1953value,xiao2025tokenshapley,enouen2023textgenshap}.
Mamba-1 admits an implicit-attention reformulation and dedicated relevance rules~\citep{ali2024hidden,jafari2024mambalrp}, but we know of no extension of them to gated delta-rule layers or the interleaved hybrids deploying them, where hybrid-model interpretability relies on component ablation and cache-level interventions~\citep{borobia2026component,afendulev2026hybrid}, and in our reproduction the pinned FlashTrace value path fails to reconstruct a Qwen3.5 mixer output (\cref{app:implementation}).

\paragraph{Black-box and mask-search methods.}
Black-box methods need scoring access only: ContextCite fits a sparse surrogate to random ablations~\citep{cohenwang2024contextcite}, AttriBoT approximates leave-one-out with cached prefixes and proxies~\citep{liu2025attribot}, CAMAB selects subsets by Thompson sampling~\citep{pan2026camab}, TracLLM searches long contexts~\citep{wang2025tracllm}, and ReAGent and MExGen extend perturbation to tokens and to text-only APIs~\citep{zhao2024reagent,paes2025mexgen}.
Mask optimization against a black-box score has a long history in vision: learned sparse or fixed-area masks~\citep{fong2017meaningful,fong2019extremal}, random-mask averaging~\citep{petsiuk2018rise}, superpixel subset selection by greedy, phase-window or cross-entropy search~\citep{chen2024less,chen2025vps,gu2025phasewin,gu2026trace}, unified as removal-based explanations by \citet{covert2021explaining}; in text, learned rationales~\citep{lei2016rationalizing,bastings2019interpretable} or $k$-sparse local search~\citep{hase2021ood}.
Word and clause boundaries delimit the local expressions carrying a dependence, and explanation methods for classifiers have long used this structure to \emph{score} or \emph{organize} spans~\citep{lei2016rationalizing,chen2020hedge,jin2020hierarchical,tsang2020archipelago}, while prior mask-search work obtains a complete budget-nested order only through a further model-querying step~\citep{hase2021ood,gu2026trace}.

\paragraph{Evaluating attribution.}
Deletion-based faithfulness metrics (AOPC, comprehensiveness and sufficiency, insertion/deletion AUC) are standard~\citep{nguyen2018comparing,deyoung2020eraser,petsiuk2018rise,chan2022comparative}, with top-$k$ log-probability drop the established form for LLM context attribution~\citep{cohenwang2024contextcite,liu2025attribot}; their pitfalls are documented: out-of-distribution inputs~\citep{hooker2019benchmark,hase2021ood,madsen2022recursive}, non-comparable bounds across models~\citep{edin2025naopc}, operator dependence~\citep{kamahi2024counterfactuals,basu2026ice} and magnitude blindness~\citep{zhao2023incorporating,walker2024mas}.
Agreement with human or reference rationales is a separate criterion~\citep{deyoung2020eraser,jacovi2020towards,ju2022logic}, known to rank methods differently in classification~\citep{nguyen2018comparing,atanasova2020diagnostic,brandl2024selfexplanations,banerjee2026lost}; broader concerns about attribution and self-explanation reliability in LLMs are surveyed elsewhere~\citep{jain2019attention,wiegreffe2019attention,bastings2020elephant,madsen2022posthoc,lyu2024towards,lanham2023measuring,turpin2023dont}.

\end{document}